%% file: main.tex
\documentclass[10pt,twocolumn,letterpaper]{article}

\usepackage[pagenumbers]{cvpr}

\input{preamble}

\definecolor{cvprblue}{rgb}{0.21,0.49,0.74}
\usepackage[pagebackref,breaklinks,colorlinks,allcolors=cvprblue]{hyperref}


\title{A Twin Knows What Pixels Don't:\\Video Generators as Physically Grounded Robot World Models}

\author{
Chen Chen$^{1,3,*}$\hspace{0.46em}Chaonan Ji$^{3,\dagger}$\hspace{0.46em}Hanzhuo Huang$^{2,3,*}$\hspace{0.46em}Xiaoqiang Liu$^{3}$\hspace{0.46em}Guoxin Zhang$^{3}$\hspace{0.46em}Pengfei Wan$^{3,\ddagger}$\\[2pt]
$^{1}$University of Chinese Academy of Sciences \quad $^{2}$ShanghaiTech University \quad $^{3}$KlingAI Research\\[1.5pt]
{\footnotesize $^{*}$This work was conducted during the authors' internships at KlingAI.\quad $^{\dagger}$Project Leader.\quad $^{\ddagger}$Corresponding Author.}\\[1.5pt]
{\small Project Page: \projecturl}
}

\begin{document}
\maketitle

\begin{strip}
  \centering
  \vspace{-1.2em}
  \includegraphics[width=0.95\textwidth]{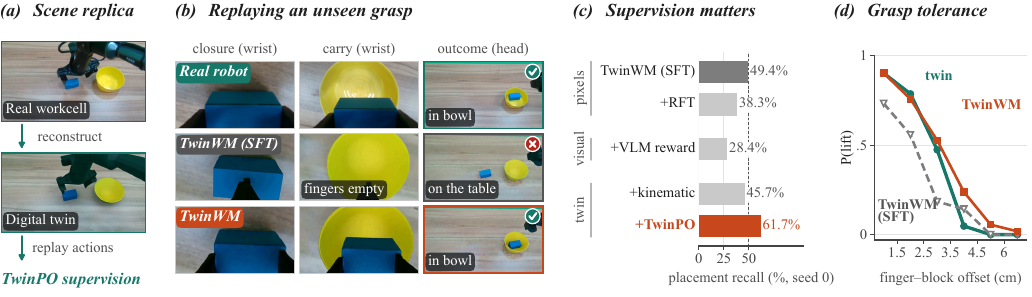}
  \vspace{0.10em}
  \captionof{figure}{\textbf{\framework grounds video world models in contact physics via a calibrated digital twin.}
  (a)~\textbf{Twin supervision.} A calibrated twin executes identical joint actions from the same initial state, supplying contact trajectories and counterfactual outcomes.
  (b)~\textbf{Held-out real grasp.} From real first frames under identical actions, \base misses the lift while \ours reproduces the placement.
  (c)~\textbf{Placement recall.} Under matched single-seed evaluation (\cref{tab:ablation}), twin supervision outperforms \base, RFT, and VLM reward.
  (d)~\textbf{Grasp tolerance.} Across lateral grasp offsets, \ours closely tracks the twin lift curve.}
  \label{fig:teaser}
  \vspace{-0.4em}
\end{strip}

\input{sec/0_abstract}
\input{sec/1_intro}
\input{sec/2_related}
\input{sec/3_method}
\input{sec/4_experiments}
\input{sec/5_conclusion}

\clearpage
{
  \small
  \bibliographystyle{ieeenat_fullname}
  \bibliography{main}
}

\clearpage
\appendix
\setcounter{figure}{0}
\setcounter{table}{0}
\renewcommand{\thefigure}{S\arabic{figure}}
\renewcommand{\thetable}{S\arabic{table}}
\raggedbottom
\input{sec/A_appendix}

\end{document}

%% file: preamble.tex
\usepackage{iftex}

\usepackage{newtxmath}
\ifXeTeX
  \usepackage[no-math]{fontspec}
\fi
\graphicspath{{figs/}}
\usepackage{cuted}
\usepackage{multirow}
\usepackage{array}
\usepackage{tabularx}
\usepackage{makecell}
\usepackage{bm}
\usepackage{dsfont}
\usepackage{pifont}
\usepackage{colortbl}
\usepackage{microtype}
\usepackage{placeins}

\newcommand{\method}{TwinPO\xspace}
\newcommand{\methodlong}{Twin Preference Optimization\xspace}
\newcommand{\framework}{TwinWM\xspace}
\newcommand{\base}{\mbox{TwinWM (SFT)}\xspace}
\newcommand{\ours}{TwinWM\xspace}

\newcommand{\policy}{$\pi_{0.5}$\xspace}
\newcommand{\projecturl}{\url{https://chenchen235.github.io/TwinWM/}}

\DeclareMathOperator*{\argmin}{arg\,min}

\DeclareMathOperator{\clip}{clip}
\newcommand{\E}{\mathbb{E}}

\newcommand{\R}{\mathcal{R}}
\newcommand{\Sim}{\mathcal{S}}
\newcommand{\vst}{\mathbf{s}}

\newcommand{\ystar}{y^{\star}}
\newcommand{\tstar}{^{\star}}
\newcommand{\Rlaw}{R_{\mathrm{law}}}
\newcommand{\Rcf}{R_{\mathrm{cf}}}

\newcommand{\brender}{b_{\mathrm{render}}}
\newcommand{\bdrift}{b_{\mathrm{drift}}}

\newcommand{\best}[1]{{\bfseries\boldmath #1}}

\newcommand{\up}{\ensuremath{\uparrow}}
\newcommand{\down}{\ensuremath{\downarrow}}
\definecolor{oursrow}{RGB}{253,240,232}
\definecolor{twpo}{RGB}{200,71,27}
\definecolor{twteal}{RGB}{23,120,106}

\makeatletter
\renewcommand\paragraph{\@startsection{paragraph}{4}{\z@}{2.5pt plus 1pt minus 0.5pt}{-0.5em}{\normalfont\normalsize\bfseries}}
\makeatother

\newif\ifautofinal
\autofinaltrue

\input{gen/l2_numbers}
\input{gen/l3_numbers}
\input{gen/cf_numbers}
\input{gen/cl_numbers}
\input{gen/audit_numbers}

\newcommand{\papertablestyle}{\footnotesize\renewcommand{\arraystretch}{1.00}}

%% file: gen/audit_numbers.tex
\newcommand{\AuditAnnAgree}{95.8}

\newcommand{\AuditKappa}{0.90}

\newcommand{\AuditReaderHumanOurs}{97.5}
\newcommand{\AuditReaderHumanSft}{96.1}

\newcommand{\AuditReproDiffHi}{18.8}
\newcommand{\AuditReproDiffLo}{5.6}
\newcommand{\AuditReproOurs}{63.4}
\newcommand{\AuditReproSft}{50.9}

%% file: sec/0_abstract.tex
\begin{abstract}
Action-conditioned video world models learn robot dynamics through pixel reconstruction. In manipulation, however, physical contact occupies only a tiny fraction of the image: shifting a gripper by a few millimeters can turn a grasp into a miss, yet recorded demonstrations observe only a single executed outcome. We present \framework, which pairs a pretrained video generator with a calibrated digital twin during training while running purely from camera images and joint actions at test time. We adapt a 33B video-audio generator into a camera-aware multi-view robot world model by injecting joint actions through its stereo audio pathway. Executing identical actions in the twin, including counterfactual edits never run on the real robot, supplies both balanced trajectories under scarce real data and ground-truth contact states for \methodlong (\method). \method recovers 3D gripper and object motion from predicted views and updates a rank-128 LoRA adapter via contact-weighted Flow-DPO. On our AgileX Piper workcell, \ours outperforms its SFT backbone (\base) by raising held-out placement recall from 48.1\% to 64.8\% and lifting real-image recall fivefold (10.0\% to 50.0\%), while cutting grasp-offset lift-curve error by 73\%, halving closed-loop rendering bias, and raising five-policy ranking against the twin from $\rho{=}$0.616 to 0.895. Across four external real-robot benchmarks from Interactive World Simulator, \ours consistently improves counterfactual accuracy over rigid, deformable, granular, and planar pushing tasks. Finally, on a dark Franka FR3 rig with only 33 real demonstrations, two-stage twin grounding raises dark real-robot agreement from 55.0\% to 85.0\%, eliminates real-init closed-loop false placements (56.5\% to 0.0\%), triples realized policy success in the twin (7.1\% to 21.4\%), and unlocks statistically significant nine-policy ranking ($\rho{=}$0.77, 95\% CI $[0.12, 0.89]$).
\end{abstract}

%% file: sec/1_intro.tex
\section{Introduction}
\label{sec:intro}

Action-conditioned video world models predict future multi-view camera observations from initial images and robot actions, enabling offline policy learning~\cite{wmpo2026,wovr2026,vlambpo2026} and closed-loop policy evaluation~\cite{worldgym2026,worldarena2026,pilworld2026,giga_world2026}. In manipulation, however, visual realism does not guarantee physical fidelity. During pick-and-place, a robot arm traces an identical trajectory toward the bowl regardless of whether its fingers captured the object; hallucinating a grasped block turns a failed policy into an apparent success.

\begin{figure}[t]
  \centering
  \includegraphics[width=0.90\columnwidth]{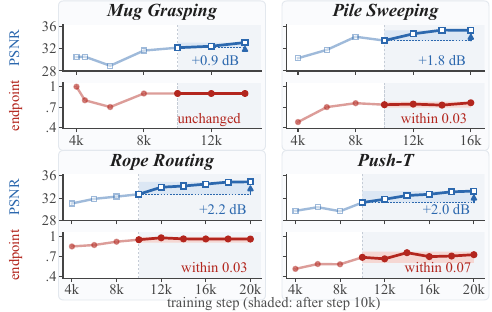}
  \vspace{-0.45em}
  \caption{\textbf{Visual reconstruction keeps improving after physical accuracy plateaus.}
  Across four IWS tasks~\cite{wang2026iws}, extended SFT raises PSNR by 0.9--2.2\,dB (top) while mug agreement and final-mask F-score stay flat within 0.07 of 10k values (bottom).}
  \label{fig:plateau}
  \vspace{-0.5em}
\end{figure}

Supervised fine-tuning (SFT) optimizes pixel or latent reconstruction over recorded demonstrations, where brief fingertip contact contributes negligibly to reconstruction loss. Across four real-robot tasks from Interactive World Simulator (IWS)~\cite{wang2026iws}, extended SFT steadily raises PSNR while physical task accuracy plateaus (\cref{fig:plateau}). Visual reward models~\cite{peng2026reworld,li2026dreamtrue} remain confined to 2D appearance—gripper fingers can overlap an object in image space even when they miss in 3D—and recorded datasets reveal only the single executed outcome, offering no ground truth for counterfactual action perturbations.

We introduce \framework, which grounds an action-conditioned video world model using a calibrated digital twin during training (\cref{fig:teaser}(a)). Executing identical joint actions from the same initial scene resolves both 3D fingertip contact and counterfactual outcomes. By fitting gripper and object meshes across generated views, we recover contact timing and 3D object motion directly from predicted pixels and verify them against the twin. On top of this readout, \methodlong (\method) turns twin verification into targeted contact supervision (\cref{fig:method}): when candidate rollouts for the same actions disagree at grasp, transport, or release, \method ranks them by physical plausibility and twin agreement and updates a LoRA adapter via contact-weighted Flow-DPO. Under scarce real data on a new embodiment, the twin first supplies balanced trajectories with dual-domain camera geometry before \method sharpens contact boundaries. Crucially, the twin is used only during training; at test time, \ours runs purely from camera images and joint actions (\cref{fig:teaser}(b)).

We validate \framework across three complementary regimes—a calibrated AgileX Piper workcell, four IWS benchmarks spanning rigid, deformable, granular, and planar materials, and a dark Franka FR3 rig with 33 real demonstrations ($\sim$9\,min)—making three main contributions:
\begin{itemize}[leftmargin=*,itemsep=1pt,topsep=1.5pt]
  \item \textbf{Twin-grounded world modeling (\framework).} We adapt a 33B video-audio generator into a camera-aware multi-view robot world model paired with a training-time digital twin, with zero simulator dependence at inference.
  \item \textbf{Contact-focused preference optimization (\method).} We combine multi-view physical plausibility with counterfactual twin agreement in an offline contact-weighted Flow-DPO objective with winner-loss regularization and demonstration anchoring.
  \item \textbf{Physical fidelity and closed-loop evaluation gains.} \ours lifts Piper real-image recall fivefold (10.0\% to 50.0\%), cuts grasp-offset lift-curve error by 73\%, improves counterfactual accuracy across all four IWS materials, exposes and halves closed-loop rendering bias, and raises policy ranking against the twin from $\rho{=}0.616$ to $0.895$ on Piper and to $\rho{=}0.77$ across nine policies on dark Franka FR3.
\end{itemize}

%% file: sec/2_related.tex
\section{Related Work}
\label{sec:related}

\paragraph{Video world models for robotics.}
Action-conditioned world models predict visual futures from robot actions~\cite{hafner2023dreamerv3,hafner2025dreamer4,yang2024unisim,zhu2025irasim,huang2025vid2world,onex2024} or latent actions~\cite{bruce2024genie}, with autonomous play expanding interaction coverage~\cite{yin2026playworld}. They increasingly support offline policy optimization~\cite{wmpo2026,wovr2026,vlambpo2026} and closed-loop policy evaluation~\cite{worldgym2026,worldarena2026,pilworld2026,giga_world2026,veoworld2025,ctrlworld2025}. Beyond general video physics suites~\cite{bear2021physion,bansal2024videophy,kang2024howfar,motamed2025physicsiq}, robotics benchmarks directly measure policy-level fidelity: IWS~\cite{wang2026iws} outperforms Cosmos~\cite{cosmos2025} and Dreamer4~\cite{hafner2025dreamer4} on real-robot rollouts, while SC3-Eval~\cite{sc3eval2026} checks failure-mode recurrence. Whereas recent conditioning projects planned trajectories~\cite{li2026dreamtrue} or contact flows~\cite{contactflow2026} into image space, \framework feeds normalized joint actions into the synchronized stereo audio pathway of MiniMax H3~\cite{minimaxh3} and couples calibrated views via PRoPE~\cite{prope2025}.

\paragraph{Digital twins for physical supervision.}
Physics simulators enable counterfactual rollouts for rigid and deformable manipulation~\cite{liu2024physgen,zhang2024physdreamer}, while real-to-sim pipelines~\cite{torne2024rialto,dai2024acdc,abouchakra2025realissim,chen2025robotwin,li2024simpler} and executable scene programs~\cite{wang2026chronoagentic,zhang2026code2worlds2} hold scenes fixed under action perturbations. Unlike hybrid predictors such as VPTwin~\cite{vptwin2026} that keep the simulator active at test time, \framework uses the twin strictly as a training-time oracle and low-data coverage source.

\paragraph{RL post-training for video generation.}
Preference and verifiable-reward post-training~\cite{ouyang2022rlhf,rafailov2023dpo,tulu3_2024,deepseekr1_2025} has been extended to perceptual video alignment~\cite{videodpo2025}, real-video rewards~\cite{wu2025rlvrworld}, 3D constraints~\cite{worldr1_2026}, embodied visual reward models~\cite{peng2026reworld,li2026dreamtrue,abotphysworld2026}, feature matching~\cite{zhang2025mindv}, adversarial preferences~\cite{robotapo2026}, and tactile-visual or kinematic checks~\cite{xing2026physcanvas,eva2026,zhang2026physrvg}. Online diffusion and flow RL~\cite{black2024ddpo,liu2025flowgrpo,dancegrpo2025,zheng2026diffusionnft,shao2025values} incurs high sampling cost and variance on long multi-view rollouts. Extending Diffusion-DPO~\cite{wallace2024diffusiondpo} and Flow-DPO~\cite{liu2025flowdpo}, \method runs offline updates over curated contact disagreements, substituting twin executions when all sampled grasps fail, with contact-localized weighting, a winner-loss hinge~\cite{pal2024smaug}, and demonstration anchoring.

%% file: sec/3_method.tex
\section{Method}
\label{sec:method_all}

\subsection{Overview and Digital Twin Replay}
\label{sec:overview}
\begin{figure*}[t]
  \centering
  \includegraphics[width=0.92\textwidth]{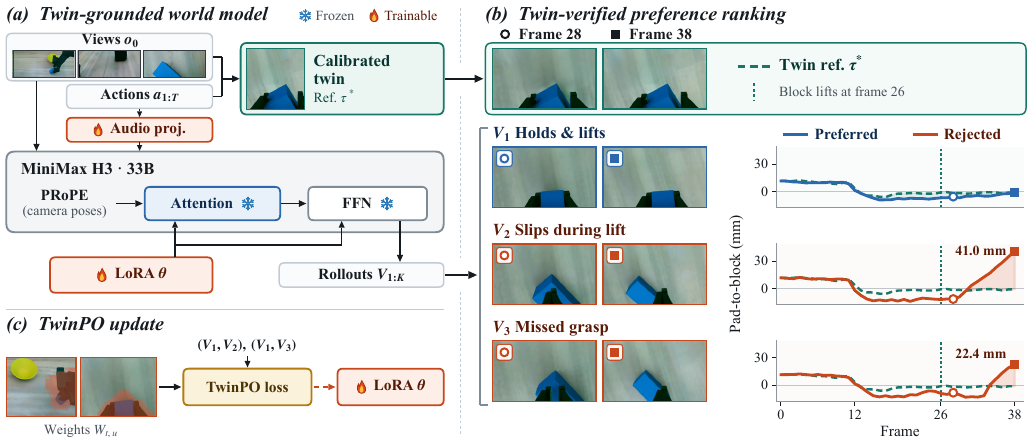}
  \vspace{-0.6em}
  \caption{\textbf{Overview of \framework and \method.}
  (a)~Joint actions enter the 33B MiniMax H3 video generator via its stereo audio projection while the calibrated twin executes identical actions from the same initial scene.
  (b)~Vertical guides mark twin lift-off (frame 26); circles and squares mark frames 28 and 38. Solid curves plot fitted gripper--object distance and dashed curves plot twin reference $\tau\tstar$ (negative values denote mesh overlap): $V_1$ matches the twin lift, whereas $V_2$ slips ($41.0$\,mm) and $V_3$ misses ($22.4$\,mm).
  (c)~\method forms pairs $(V_1,V_2)$ and $(V_1,V_3)$ and focuses Flow-DPO updates on contact regions and intervals.}
  \label{fig:method}
  \vspace{-0.55em}
\end{figure*}

Given initial multi-view observations $o_0$ and joint actions $a_{1:T}$, an action-conditioned world model $p_\theta(\cdot\mid o_0, a_{1:T})$ synthesizes a future rollout $V$, while a calibrated Isaac Sim digital twin~\cite{isaacsim} $\Sim$ executes identical actions from the corresponding initial physical state $\vst_0$ (\cref{fig:method}(a)). Camera intrinsics, extrinsics, joint offsets, and base transforms are calibrated once per platform; measured object meshes are aligned to $o_0$ to initialize $\vst_0$ (Piper silhouette IoU 0.85--0.98, gripper reprojection error 3--7\,px; Appendix~\ref{app:system}). Holding $\vst_0$ fixed, $\Sim$ executes both recorded and counterfactual actions—reproducing all 15 real Piper demonstrations and preserving 25/26 successes and 43/43 failures on self-replay—supplying counterfactual contact ground truth for \method (\cref{fig:method}(b,c)) and balanced low-data coverage (\cref{sec:twostage}). At inference, the world model runs purely from camera images and joint actions.

\subsection{Action-Conditioned Video World Model}
\label{sec:wm}
We adapt MiniMax H3~\cite{minimaxh3}, a 33B rectified-flow video-audio transformer whose 3D rotary encoding aligns stereo audio tokens with video frames on a shared temporal grid. Mapping each arm's 32-dim normalized action vector (8 arm joints by kinematic role, gripper opening, torso/head/base motion, embodiment ID, and null-action flag; Appendix~\ref{app:system}) onto a stereo audio channel preserves frame-level synchronization across arms without altering the backbone. We freeze pretrained weights and train the action input projection and rank-128 LoRA adapters in attention and FFN layers with flow-matching loss on predicted video tokens only.

Head and wrist camera views are tiled onto a single canvas ($480{\times}640$ per view; two fixed cameras on IWS). Where camera calibration is available, PRoPE~\cite{prope2025} injects relative pairwise camera transforms (updated online from wrist FK) into the 32 unused rotary channels per attention head, ramped smoothly from the identity to preserve pretrained dynamics with zero added parameters and raise held-out 370-frame replay PSNR from 15.7 to 17.5\,dB. Supplying an empty text embedding ensures generation follows actions rather than language priors, lowering action-swap and arm-freeze PSNR against nominal rollouts from 33.5 and 41.5\,dB to 18.3 and 18.2\,dB (\cref{tab:probe}). We pretrain across eight RoboCOIN platforms~\cite{robocoin2025} (107k cleaned episodes, 644k 124-frame windows, PRoPE on 389 calibrated collections) and train task-specific LoRA adapters to obtain \base, which rolls out autoregressively in 39-frame chunks.

\subsection{\methodlong (\method)}
\label{sec:method}
For condition $c=(o_0, a_{1:T})$, the twin outputs reference trajectory $\tau\tstar = \vst\tstar_{1:T} = \Sim(\vst_0, a_{1:T})$ and outcome $\ystar = Y(\vst\tstar_{1:T})$, where $\vst_t=(G_t,O_t)$ collects gripper and object poses. Because gripper and object occupy only $\sim$13\% of a 39-frame latent chunk, reconstruction losses severely underweight contact. We recover predicted physical states $\Phi(V)$ via multi-view analysis-by-synthesis~\cite{yuille2006abs}, targeting outcome fidelity $F(\theta) = \E_c \Pr_{V\sim p_\theta(\cdot\mid c)}[Y(\Phi(V))=\ystar]$.

We frame alignment around maximizing expected contact reward $\R(V;c)$ with a KL penalty against frozen \base $p_{\mathrm{ref}}$:
{\footnotesize\begin{equation}
  \max_\theta\,\E_{c}\!\big[\E_{V\sim p_\theta(\cdot\mid c)}\R(V;c) - \beta D_{\mathrm{KL}}(p_\theta(\cdot\mid c)\,\|\,p_{\mathrm{ref}}(\cdot\mid c))\big],
  \label{eq:objective}
\end{equation}}
whose optimum $p^\star \propto p_{\mathrm{ref}}\exp(\R/\beta)$~\cite{rafailov2023dpo} motivates offline preference optimization via a flow-matching surrogate (\cref{eq:fm,eq:loss}).

\paragraph{State recovery and physical/counterfactual rewards.}
At each frame $t$, we segment gripper and object silhouettes $M^{v}_{g,t}, M^{v}_{o,t}$ across views $v$ with SAM~2~\cite{ravi2024sam2}. We refine the lagged-FK gripper pose via a bounded 6-DoF link correction $\Delta\xi_t \in \mathfrak{se}(3)$ and gripper opening $q_{g,t}$, and solve for rigid object pose $\hat O_t$ through differentiable soft-silhouette rendering (Appendix~\ref{app:twinpo}):
{\footnotesize\begin{equation}
\begin{aligned}
  \Delta\hat\xi_t, \hat q_{g,t} &= \argmin_{\|\Delta\xi\|\le\epsilon_\xi,\,q_g}\textstyle\sum_v d\big(\Pi_v\,\mathcal{G}(q_t;\,\Delta\xi, q_g),\, M^{v}_{g,t}\big),\\
  \hat O_t &= \argmin_{O \in \mathrm{SE}(3)} \textstyle\sum_v d\big(\Pi_v\,\mathcal{M}(O),\, M^{v}_{o,t}\big),
\end{aligned}
\label{eq:readout}
\end{equation}}
where $\Pi_v$ renders mesh silhouettes into view $v$ and $d$ combines $1{-}\mathrm{IoU}$ with truncated Chamfer distance. For rigid manipulation (Piper, Franka), intrinsic plausibility $\Rlaw$ aggregates eight linearly calibrated checks $r_j\in[0,1]$ (interpenetration, gripper tracking, rigidity, causal motion, support, in-hand slip, smoothness, and multi-view consistency) into:
\begin{equation}
  \Rlaw = \tfrac12\,\textstyle\sum_j \bar w_j\, r_j + \tfrac12 \min_{j\in\mathcal{J}} r_j,
  \label{eq:law}
\end{equation}
where $\mathcal{J}$ spans all enabled geometric checks so averaging cannot mask severe violations. Counterfactual agreement $\Rcf = \sum_k \bar\alpha_k c_k$ averages event-timing, contact-trajectory, and outcome match against $\tau\tstar$. Combining hard violation indicator $H\in\{0,1\}$ and action-tracking gate $g\in\{0,1\}$ gives ($\kappa{=}0.4$; full terms and weights in Appendix~\ref{app:twinpo}):
\begin{equation}
  \R(V;c) = (1-H)\, g\, \Rlaw\,\big[\kappa + (1-\kappa)\,\Rcf\big].
  \label{eq:reward}
\end{equation}
On pre-training validation windows, penetration and slip separate grasps from failures (ROC-AUC 0.75 and 0.71) and trajectory match reaches 0.80 AUC on release. For deformable, granular, and planar tasks lacking rigid meshes (IWS, \cref{sec:exp_iws}), $\Phi(V)$ instantiates directly to task-matched geometric projections—overhead masks, pile occupancy, or 2D pose—verified against twin execution (Appendices~\ref{app:twinpo} and~\ref{app:iws}).

\paragraph{Preference pairs and contact-weighted Flow-DPO.}
We sample $K{=}4$ candidates per 39-frame nominal or counterfactual window (keep-open, freeze, early release, or yaw offset). A pair $(V_w, V_l)$ is retained when candidates visibly disagree on a contact event ($C{=}1$) and exceed margin $\delta{=}0.1$:
\begin{equation}
  \R(V_w;c) - \R(V_l;c) \ge \delta \qquad\text{and}\qquad C(V_w, V_l) = 1.
  \label{eq:pairs}
\end{equation}
When all samples miss a lift achieved by the twin, the twin execution serves as $V_w$ for those exact actions (\cref{fig:method}(b,c)), while drawing rejected clips $V_l$ from an earlier checkpoint supplies crisp contact failures without inducing blur (\cref{tab:negatives}). Let $x_0=\mathcal{E}(V)$ and $x_\sigma=(1-\sigma)x_0+\sigma\varepsilon$. We focus flow-matching gradients on contact intervals ($\omega_t{=}1$ inside, $0.4$ outside) and shared gripper--object tokens $m_{t,u}$ via $W_{t,u} = \omega_t (1 + 4 m_{t,u})$:
{\footnotesize\begin{equation}
  \ell_\theta(V) = \E_{\sigma,\varepsilon}\!\left[\frac{\sum_{t,u} W_{t,u}\|v_\theta(x_\sigma,\sigma,c)_{t,u} - (\varepsilon - x_0)_{t,u}\|_2^2}{\sum_{t,u} W_{t,u}}\right].
  \label{eq:fm}
\end{equation}}
Letting $\Delta_\theta(V) = \ell_\theta(V) - \ell_{\mathrm{ref}}(V)$ against frozen \base, our \method surrogate combines Flow-DPO~\cite{wallace2024diffusiondpo,liu2025flowdpo}, a winner-loss hinge~\cite{pal2024smaug}, and uniform-weight flow-matching anchoring ($\ell^{\mathrm{unif}}_\theta$, $W_{t,u}{\equiv}1$) on recorded demonstrations $V^{\mathrm{ref}}$:
\begin{equation}
\begin{aligned}
  \mathcal{L}(\theta) = &-\log\operatorname{sigmoid}\big(-\beta\,[\Delta_\theta(V_w) - \Delta_\theta(V_l)]\big)\\
  &+ \lambda_a\,[\Delta_\theta(V_w)]_+ \;+\; \lambda_{r}\,\ell^{\mathrm{unif}}_\theta(V^{\mathrm{ref}}),
\end{aligned}
\label{eq:loss}
\end{equation}
where $[z]_+=\max(z,0)$. The hinge limits likelihood drift on winners (cutting winner-loss rise from $+0.15$ to $+0.07$; \cref{tab:negatives}), while anchoring preserves nominal dynamics. Because pairs are scored offline and cached by clip hash, optimizing the rank-128 LoRA adapter requires only 60 gradient updates without online rollouts (hyperparameters in Appendix~\ref{app:twinpo}).

\subsection{Two-Stage Grounding under Scarce Real Data}
\label{sec:twostage}
Under abundant data ($\sim$600 episodes/task on IWS), SFT already covers basic kinematics and appearance, so \method alone suffices. Under scarce real data on a new embodiment (33 dark Franka FR3 demos, $\sim$9\,min), Real-only SFT overfits background appearance. \framework resolves this regime in two non-interchangeable stages: \textbf{Stage~1 (Twin-augmented SFT)} jointly trains on scarce real demos and balanced twin episodes covering shifted layouts and near-miss closures with dual-domain PRoPE; \textbf{Stage~2 (\ours)} runs offline \method with real replay. As \cref{sec:exp_franka} shows, twin augmentation solves low-data open-loop replay yet leaves grasp boundaries overly conservative; \method restores contact recall and unlocks closed-loop policy ranking.

%% file: sec/4_experiments.tex
\section{Experiments}
\label{sec:exp}

Our experiments address four central questions:
\textbf{(Q1)}~Does twin supervision improve physical contact fidelity, real-image transfer, and grasp-boundary calibration (\cref{sec:exp_fidelity})?
\textbf{(Q2)}~Which supervision signals, reward terms, pair designs, and RL algorithms drive these gains (\cref{sec:exp_supervision})?
\textbf{(Q3)}~Do physical gains translate to trustworthy closed-loop policy evaluation rather than error cancellation (\cref{sec:exp_policy})?
\textbf{(Q4)}~Does \framework generalize across four IWS materials (\cref{sec:exp_iws}) and transfer to a dark 33-demo Franka FR3 rig via two-stage grounding (\cref{sec:exp_franka})?

\subsection{Workcell Contact Fidelity and Calibration (Q1)}
\label{sec:exp_fidelity}

\paragraph{Setup and verification.}
Our primary workcell uses an AgileX Piper arm (head + two wrist cameras, 1.6--2.5\,px reprojection error) performing block pick-and-place into a bowl. We fine-tune \base on 1,634 twin episodes (790 successes, 844 contact failures) and curate 194 \method pairs (93 generated winners, 101 twin/real reference winners) from five layouts in one scene. Evaluation runs on 18 held-out layouts across 11 unseen scenes with fine-tuned \policy~\cite{pi05} checkpoints across: (1)~open-loop replay of 158 trajectories (2 seeds = 316 rollouts, 162 twin successes); (2)~290 yaw-perturbed grasp-offset windows scored by a calibrated lift detector (97.8\% twin agreement); and (3)~real-image initialization from 15 successful teleoperation demos (2 seeds = 30 replays). Outcomes are scored by a frozen multi-view VLM evaluator (30/30 twin agreement; 120-clip blinded human audit: \AuditAnnAgree\% inter-annotator agreement, $\kappa{=}\AuditKappa$, human--VLM agreement \AuditReaderHumanSft\% / \AuditReaderHumanOurs\%; Appendix~\ref{app:workcell}).

\input{tables/tab_main}

\begin{figure}[t]
  \centering
  \includegraphics[width=0.91\columnwidth]{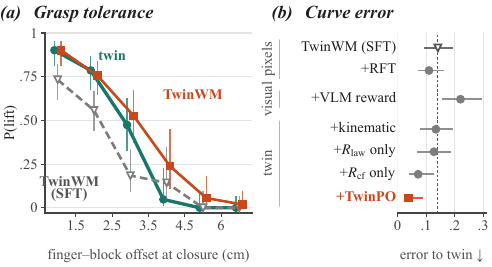}
  \vspace{-0.85em}
  \caption{\textbf{Lift probability calibration across lateral grasp offsets.} (a)~Twin and predicted lift rates across six bins (95\% Wilson CIs). \ours tracks the critical 1.5--2.5\,cm boundary. (b)~Lift-curve error across objectives (95\% bootstrap CIs over 43 source trajectories).}
  \label{fig:contact}
  \vspace{-0.5em}
\end{figure}

\paragraph{Replay, real initialization, and grasp tolerance.}
In \cref{tab:main} (qualitative modes in \cref{fig:qual_supp}), \ours cuts missed grasps by 55\% (58 to 26), raising placement recall from 48.1\% to 64.8\% ($+16.7$\,pp) and outcome agreement from 72.8\% to 81.0\% ($+8.2$\,pp, 95\% CI $[3.5, 13.0]$) with negligible false placements (3 vs.\ 2 on 154 failures), approaching the sampling repeatability ceiling and staying positive past 400 rollout steps (\cref{fig:modes,tab:floors}). Blinded human consensus confirms the gain (\AuditReproSft\% to \AuditReproOurs\%, 95\% CI $[\AuditReproDiffLo, \AuditReproDiffHi]$). Across 200 open-loop rollouts of five policies, success-rate MAE drops 34\% (0.235 to 0.155), with a minor pixel shift (PSNR $-0.40$\,dB) while VLM perceptual diagnostics improve on every axis (Appendix~\ref{app:workcell}). From real first frames (\cref{fig:teaser}(b)), \ours lifts recall fivefold from 10.0\% to 50.0\% ($p{=}0.004$; 9/15 demos improved, 0 regressions; under matched seeds, 2/15 to 8/15 from real frames and 5/15 to 11/15 from renders). Across 290 grasp-offset windows (\cref{fig:contact}), \ours cuts binned lift-curve error by 73\% (0.141 to 0.038, 95\% CI $[-0.146, -0.029]$; bin discrepancy 41/290 to 11/290), with the largest gain at the critical 1.5--2.5\,cm boundary where \base undercounts lifts by 16 vs.\ only 2 for \ours. Per-window exact agreement rises from 235/290 (81.0\%) to 249/290 (85.9\%), recovering 33 lifts while losing 4 alongside a modest false-lift increase at large offsets (\cref{tab:offset_counts}).

\input{tables/tab_ablation}

\subsection{Supervision and RL Ablations (Q2)}
\label{sec:exp_supervision}
Under identical backbone, candidate pool, and update budget on 158 held-out replays (\cref{tab:ablation}), \ours reaches 61.7\% recall ($+11$ net agreements over \base), whereas RFT drops to 38.3\% ($-9$) and the VLM reward baseline falls to 28.4\% ($-16$) while more than doubling rendering artifacts (\cref{tab:quality}). Visually plausible appearance alone cannot resolve 3D fingertip contact; twin verification is essential. Kinematics alone degrades agreement ($-5$, error 0.134); $\Rlaw$ alone adds $+5$ (error 0.128) and $\Rcf$ alone cuts error to 0.072 ($+1$), whereas combining both achieves $+11$ ($p{=}0.021$ vs.\ $\Rcf$) and 0.038 error. Mixing generated and reference winners is equally vital: 104 mixed pairs gain $+10$, while generated-only ($-11$, error 0.276) lacks hard positives and reference-only ($-4$, error 0.207) induces an appearance shortcut. Visible contact pairing ($C{=}1$) beats final-outcome pairing by 7--9 replays, and removing demo anchoring ($\lambda_r{=}0$) raises error to 0.062 while twin-video flow matching degrades it to 0.066 (\cref{tab:negatives}). Offline \method also outperforms heavier online RL: continuing from \ours with online DiffusionNFT~\cite{zheng2026diffusionnft} (912 fresh rollouts, $\sim$16$\times$ the offline budget) yields no gain ($+8$ vs.\ $+11$, $p{=}0.58$), and online Flow-GRPO~\cite{liu2025flowgrpo} or DiffusionNFT from \base degrades below \base ($-6$ and $-5$; \cref{fig:training}).

\subsection{Closed-Loop Policy Ranking and Bias (Q3)}
\label{sec:exp_policy}

\input{tables/tab_policy_replay}

Let a policy act natively in the twin with actions $a$ and outcome $\ystar(a)$, and on world-model frames with actions $\tilde a$ and predicted outcome $\hat y$. Replaying $\tilde a$ in the twin from the same initial state decomposes net evaluator bias into rendering bias and policy drift:
{\small\begin{equation}
  \underbrace{\E[\hat y]\!-\!\E[\ystar(a)]}_{b}
  = \underbrace{\E[\hat y]\!-\!\E[\ystar(\tilde a)]}_{\brender}
  + \underbrace{\E[\ystar(\tilde a)]\!-\!\E[\ystar(a)]}_{\bdrift}.
  \label{eq:bias_decomp}
\end{equation}}
\begin{figure}[t]
  \centering
  \includegraphics[width=0.72\columnwidth]{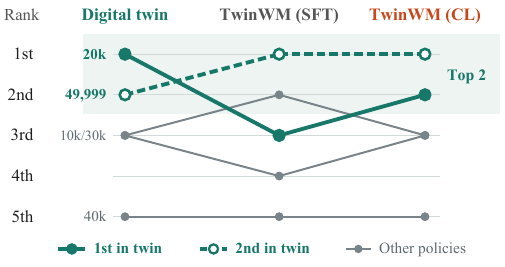}
  \vspace{-0.8em}
  \caption{\textbf{Closed-loop ranking of five \policy checkpoints on Piper.} \ours (CL) recovers the top-two policy set ($\rho{=}0.895$, $\text{MMRV}{=}0.007$), whereas \base misranks the top checkpoint.}
  \label{fig:policy_selection_main}
  \vspace{-0.5em}
\end{figure}
Across ten held-out layouts (220 episodes/evaluator; \cref{tab:policy_replay}, \cref{fig:policy_selection_main}), directly transferring open-loop \ours ($\lambda_r{=}0.5$) leaves policy-state drift ($\rho{=}0.649$, MAE $0.152$; Appendix~\ref{app:workcell}). Adding 127 closed-loop rollout pairs from two checkpoints on five training layouts ($\lambda_r{=}10$) yields \ours (CL), which recovers the top-two policy set (20k and 49,999), lifting Spearman $\rho$ from 0.616 to 0.895, Pearson $r$ from 0.761 to 0.951, cutting MMRV~\cite{li2024simpler,sc3eval2026} by 78\% (0.030 to 0.007), and lowering MAE from 0.040 to 0.030. Applying \cref{eq:bias_decomp} to 60 episodes of the top 20k policy exposes severe error cancellation in \base: 23 predicted placements vs.\ 22 native twin successes ($b{=}+1.7$\,pp) masks $+23.3$\,pp rendering bias against $-21.7$\,pp policy drift (only 9/23 succeed on replay). \ours (CL) raises confirmed placements from 9 to 12 (executability 39.1\% to 63.2\%) and halves false placements from 14 to 7 ($\Delta\brender{=}-11.7$\,pp, 95\% CI $[-23.3, -1.7]$).

\subsection{External Benchmarks across Four Materials (Q4a)}
\label{sec:exp_iws}

\input{tables/tab_iws}

\begin{figure*}[t]
  \centering
  \includegraphics[width=0.90\textwidth]{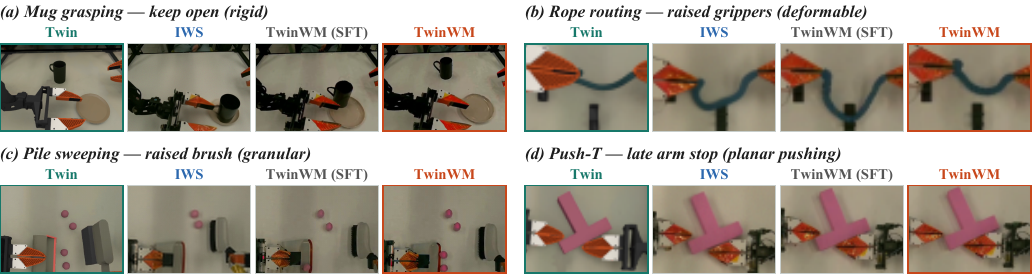}
  \vspace{-0.65em}
  \caption{\textbf{Counterfactual action edits across four IWS materials.} Synchronized final frames compare the calibrated twin, released IWS, \base, and \ours on (a)~Mug grasping (keep open), (b)~Rope routing (raised grippers), (c)~Pile sweeping (raised brush), and (d)~Push-T (late stop). Full panels appear in Appendix~\ref{app:iws}.}
  \label{fig:iws_compact}
  \vspace{-0.75em}
\end{figure*}

\begin{figure*}[t]
  \centering
  \includegraphics[width=0.84\textwidth]{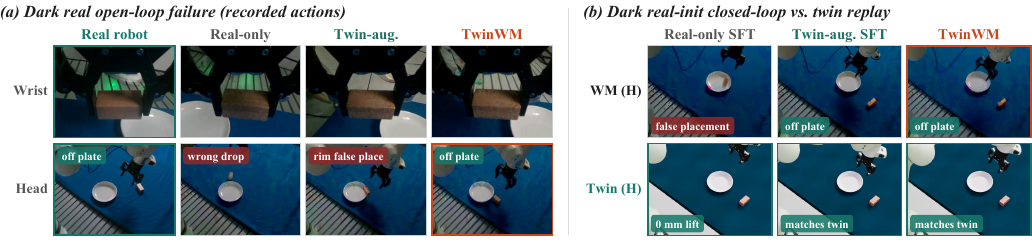}
  \vspace{-0.6em}
  \caption{\textbf{Two-stage grounding on dark Franka FR3 (33 real demos).} (a)~Dark real open-loop failure: Real-only SFT drops inaccurately and Stage~1 (Twin-aug.\ SFT) places the block onto the plate rim (false placement under the rim-inclusive strict rule on this real failure), while Stage~2 (\ours) matches the real off-plate outcome. (b)~Dark real-init closed-loop rollout vs.\ twin replay (0.0\,mm lift): Real-only SFT hallucinates placement while Stage~1 and \ours match the empty plate (full panels in Appendix~\ref{app:franka}).}
  \label{fig:franka_compact}
  \vspace{-0.75em}
\end{figure*}

We evaluate on four real-robot tasks from IWS~\cite{wang2026iws} ($\sim$600 demos/task, 10\,Hz, two views) via one shared ViperX calibration reconstructed from public recordings (Appendix~\ref{app:iws}). On ten validation episodes/task (\cref{tab:iws}, left and top right), \base surpasses released IWS models in PSNR and LPIPS on all four tasks (while IWS leads Dreamer4~\cite{hafner2025dreamer4}, Cosmos~\cite{cosmos2025}, UVA~\cite{li2025uva}, and DINO-WM~\cite{zhou2024dinowm}) and lifts final-mask F-score by 0.12--0.26 while matching 10/10 recorded mug outcomes. Under counterfactual action edits (\cref{tab:iws} bottom right, \cref{fig:iws_compact}), lightweight \method adapters restore physical response across all four materials:
\begin{itemize}[leftmargin=*,itemsep=0.5pt,topsep=1.5pt]
  \item \textbf{Mug grasping (rigid, 59 pairs):} cuts false placements from 74/125 (\base) to 50/125 across five seeds—edging past ten-frame IWS (52/125) with single-frame conditioning—and reduces two-stage MAE by 32\% vs.\ \base (0.397 to 0.269, $p{=}0.016$; IWS: 0.231).
  \item \textbf{Rope routing (deformable, 21 pairs):} follows raised twin routes in 30/30 rollouts across three seeds (vs.\ 25/30 \base and 16/30 IWS; Appendix~\ref{app:iws} notes IWS height clipping) with 1/10 nominal error.
  \item \textbf{Pile sweeping (granular, 8 pairs):} predicts both recorded and raised actions correctly on 9/10 scenes (vs.\ 7/10 \base and 6/10 IWS; raised overlap $F$: $0.566 \to 0.670 \to 0.705$).
  \item \textbf{Push-T (planar, 24 pairs):} attains the lowest displacement error (12.31\,mm vs.\ 12.88 / 16.26\,mm; $-24.3\%$ vs.\ IWS) and yaw error ($6.24^\circ$ vs.\ $6.67^\circ$ / $6.45^\circ$), classifying 15/16 paired motion branches.
\end{itemize}

\subsection{Dark Low-Data Transfer: Franka FR3 (Q4b)}
\label{sec:exp_franka}

\input{tables/tab_franka_results}
\input{tables/tab_franka_ranking}

Finally, we test a dark 7-DoF Franka FR3 rig with a black Robotiq gripper (head + single wrist, 30\,Hz) and only 33 real training demos ($\sim$9\,min), comparing \emph{Real-only SFT}, \emph{Stage~1: Twin-aug.\ SFT} (+1,593 balanced Isaac Sim episodes across 10 scenes, dual-domain PRoPE), and \emph{Stage~2: \ours} (60 Flow-DPO updates on 460 pairs with real replay). Rollouts are scored automatically by our frozen VLM evaluator plus an automated strict end-frame check requiring a single intact block on or inside the plate without wrist contradiction (60-clip blinded audit: 100\% precision on 18/18 strict placements; Appendix~\ref{app:franka}).

\textbf{Stage~1 resolves low-data open-loop replay but miscalibrates contact boundaries.} On 20 held-out dark real episodes (10 succ / 10 fail; \cref{tab:franka_results}), Stage~1 raises strict agreement from 55.0\% to 80.0\% and cuts real-init closed-loop false placements from 56.5\% (13/23) to 10.7\% (3/28, $p{=}0.006$). Yet on 118 grasp-offset windows (\cref{tab:franka_ranking}, right), Stage~1 turns overly conservative (lift recall drops to 63.2\%, balanced accuracy 74.4\%), causing nine-policy ranking across 0\%--65\% native twin success to collapse to $\rho{=}0.24$ (95\% CI $[-0.18, 0.69]$) with realized twin success stuck at 7.1\% (4/56).

\textbf{Stage~2 (\ours) restores contact boundaries and unlocks nine-policy ranking.} Applying \method on Stage~1 raises dark real strict agreement to 85.0\% (17/20, 0/10 false placements; VLM 95.0\%, $p{=}0.031$; \cref{fig:franka_compact}(a)), eliminates real-init false placements (0/28, $p{<}0.001$ vs.\ Real-only; \cref{fig:franka_compact}(b)), cuts twin-init false placements to 3.6\% (2/56, $-71\%$ vs.\ Stage~1; $p{<}0.001$ vs.\ Real-only), and triples realized policy twin successes from 7.1\% (4/56) to 21.4\% (12/56, $p{=}0.021$; realized lifts 7/56 to 15/56, closure error 59.9 to 38.1\,mm). On the 118 grasp-offset windows, \ours restores lift recall to 81.6\% (best balanced accuracy 84.8\%, $+12.7$\,pp agreement over Stage~1, $p{=}0.004$) and is the sole model achieving statistically significant nine-policy ranking: strict $\rho{=}0.77$ (95\% CI $[0.12, 0.89]$, $P(\rho{>}0){=}0.99$), VLM $\rho{=}0.67$ ($[0.15, 0.85]$, lowest VLM MAE 14.8\,pp), 93.5\% clear-pair ordering, 0/28 untrained false placements, and perfect four-tier monotonicity ($\rho{=}1.0$). Together, Piper, IWS, and Franka FR3 establish one consistent conclusion: balanced twin augmentation supplies low-data geometric coverage, whereas \method sharpens the contact manifold needed for counterfactual prediction and closed-loop policy evaluation.

%% file: tables/tab_main.tex
\begin{table}[t]
  \caption{\textbf{Piper workcell open-loop replay, grasp tolerance, and real-image initialization.} Agreement and recall are percentages; lift-curve error is weighted MAE across six grasp-offset bins.}
  \label{tab:main}
  \centering
  \papertablestyle
  \setlength{\tabcolsep}{2.8pt}
  \begin{tabular*}{\columnwidth}{@{\extracolsep{\fill}}lc>{\columncolor{oursrow}}cr@{}}
    \toprule
    Benchmark ($n$) & \base & \best{\ours} & $\Delta$ \\
    \midrule
    \multicolumn{4}{@{}l}{\emph{Open-loop replay, held-out layouts}} \\
    \quad Outcome agreement\,\up\ (316)          & 72.8 & \best{81.0} & $+8.2$ \\
    \quad Placement recall\,\up\ (162)           & 48.1 & \best{64.8} & $+16.7$ \\
    \addlinespace[2pt]
    \multicolumn{4}{@{}l}{\emph{Grasp-offset sweep}} \\
    \quad Lift-curve error\,\down\ (290 windows) & 0.141 & \best{0.038} & $-73\%$ \\
    \addlinespace[2pt]
    \multicolumn{4}{@{}l}{\emph{Real-image initialization}} \\
    \quad Placement recall\,\up\ (30 replays)    & 10.0 & \best{50.0} & $+40.0$ \\
    \bottomrule
  \end{tabular*}
  \vspace{-0.5em}
\end{table}

%% file: tables/tab_ablation.tex
\begin{table}[t]
  \caption{\textbf{Supervision, reward, pair-design, and online RL ablations on the Piper workcell.}
  Offline runs share \base, candidate pools, and update budget; online runs draw fresh rollouts (NFT: DiffusionNFT~\cite{zheng2026diffusionnft}). $\Delta n$ reports net agreement change over \base (116/158) on seed 0 (\textsuperscript{\dag}\,exact McNemar $p{<}0.05$); Recall covers 81 twin placements; Curve err.\ covers 290 grasp-offset windows.}
  \label{tab:ablation}
  \centering
  \papertablestyle
  \setlength{\tabcolsep}{3.0pt}
  \begin{tabularx}{\columnwidth}{@{}lXccc@{}}
    \toprule
    Category & Method & $\Delta n$\,\up & Recall\,\up & Curve err.\,\down \\
    \midrule
    \multirow{2}{*}{Pixels} & \base                        & --- & 49.4 & 0.141 \\
                            & $+$RFT on winners             & $-9$ & 38.3 & 0.110 \\
    \addlinespace[2pt]
    Visual                  & $+$VLM reward baseline        & $-16^{\dag}$ & 28.4 & 0.221 \\
    \addlinespace[2pt]
                            & $+$Kinematic terms only       & $-5$ & 45.7 & 0.134 \\
                            & $+$Physical score ($\Rlaw$) only & $+5$ & 58.0 & 0.128 \\
                            & $+$Counterfactual ($\Rcf$) only & $+1$ & 50.6 & 0.072 \\
    \rowcolor{oursrow}
    \cellcolor{white}       & \best{$+$TwinPO (\ours)}      & \best{$+11^{\dag}$} & 61.7 & \best{0.038} \\
    \multirow{-5}{*}{Twin}  & \quad 104 of 194 mixed pairs  & $+10$ & \best{63.0} & --- \\
    \addlinespace[2pt]
                            & \quad Generated winners only (93) & $-11^{\dag}$ & --- & 0.276 \\
                            & \quad Reference winners only (101) & $-4$ & --- & 0.207 \\
                            & \quad No demo anchor ($\lambda_r{=}0$) & $+6$ & 58.0 & 0.062 \\
    \multirow{-4}{*}{Design}& \quad Twin-video flow matching & --- & --- & 0.066 \\
    \addlinespace[2pt]
    \multirow{3}{*}{Online} & $+$DiffusionNFT               & $-5$ & 44.4 & --- \\
                            & $+$TwinPO$+$DiffusionNFT      & $+8$ & 60.5 & --- \\
                            & $+$Flow-GRPO                  & $-6$ & 40.7 & --- \\
    \bottomrule
  \end{tabularx}
  \vspace{-0.4em}
\end{table}

%% file: tables/tab_policy_replay.tex
\begin{table}[t]
  \caption{\textbf{Twin-referenced closed-loop policy selection and action replay on the Piper workcell.} Five \policy checkpoints are evaluated in closed loop (220 rollouts per evaluator) against native digital-twin success; \ours (CL) uses the dedicated closed-loop adapter ($194{+}127$ pairs, $\lambda_r{=}10$). Bottom: 60 additional rollouts of the top 20k policy replayed in the twin to verify predicted placements.}
  \label{tab:policy_replay}
  \centering\papertablestyle
  \setlength{\tabcolsep}{2pt}
  \begin{tabular*}{\columnwidth}{@{\extracolsep{\fill}}lcc>{\columncolor{oursrow}}c@{}}
  \toprule
  Checkpoint & Twin & \base & \best{\ours (CL)} \\
  \cmidrule(l){2-4}
  10k & 12/40 & 13/40 & 13/40 \\
  20k & 22/60 & 19/60 & 22/60 \\
  30k & 12/40 & 11/40 & 13/40 \\
  40k & 8/40 & 9/40 & 10/40 \\
  49,999 & 14/40 & 17/40 & 16/40 \\
  \midrule
  \multicolumn{4}{@{}l}{\emph{Closed-loop ranking agreement with twin}} \\
  \multicolumn{2}{@{}l}{Spearman $\rho$\,\up} & 0.616 & \best{0.895} \\
  \multicolumn{2}{@{}l}{Pearson $r$\,\up} & 0.761 & \best{0.951} \\
  \multicolumn{2}{@{}l}{MMRV\,\down} & 0.030 & \best{0.007} \\
  \multicolumn{2}{@{}l}{Success-rate MAE\,\down} & 0.040 & \best{0.030} \\
  \midrule
  \multicolumn{4}{@{}l}{\emph{Twin replay verification at step 20k (60 episodes)}} \\
  \multicolumn{2}{@{}l}{Predicted placements} & 23 & 19 \\
  \multicolumn{2}{@{}l}{Confirmed in twin\,\up} & 9 & \best{12} \\
  \multicolumn{2}{@{}l}{False placements\,\down} & 14 & \best{7} \\
  \bottomrule
  \end{tabular*}
\end{table}

%% file: tables/tab_iws.tex
\begin{table*}[t]
  \caption{\textbf{Evaluation on four real-robot tasks from IWS~\cite{wang2026iws}.} \emph{Left}: Reconstruction (PSNR\,/\,LPIPS, 192 steps, $128{\times}128$, avg.\ views except Push-T top) comparing published baselines~\cite{wang2026iws} (PSNR range~1) and matched 10-episode official validation rollouts (PSNR range~2 on $[0,1]$, $+6.02$\,dB offset). \emph{Top right}: Recorded outcomes (Mug agreement; others: last-five-frame final-mask F-score). \emph{Bottom right}: Counterfactual action edits against twin execution (Mug 25 edits $\times$ 5 seeds, Rope 10 $\times$ 3, Sweep 10 scenes, Push-T 8 $\times$ 2).}
  \label{tab:iws}
  \centering
  \begin{minipage}[t]{0.535\textwidth}\vspace{0pt}\centering
    \papertablestyle\setlength{\tabcolsep}{2.2pt}
    \begin{tabular*}{\linewidth}{@{\extracolsep{\fill}}lrrrr@{}}
      \toprule
      Model (PSNR\,\up\ / LPIPS\,\down) & Mug & Sweep & Rope & Push-T \\
      \midrule
      \multicolumn{5}{@{}l}{\emph{Published benchmark~\cite{wang2026iws} (PSNR range 1)}} \\
      DINO-WM~\cite{zhou2024dinowm}      & 19.87/0.192 & 19.52/0.146 & 17.36/0.234 & 17.59/0.303 \\
      UVA~\cite{li2025uva}               & 18.36/0.242 & 19.00/0.205 & 17.91/0.246 & 16.80/0.351 \\
      Cosmos~\cite{cosmos2025}           & 20.35/0.168 & 19.59/0.160 & 18.89/0.201 & 17.48/0.327 \\
      Dreamer4~\cite{hafner2025dreamer4} & 21.28/0.156 & 23.30/0.091 & 20.00/0.185 & 21.65/0.154 \\
      IWS~\cite{wang2026iws}             & \best{25.17}/\best{0.042} & \best{29.11}/\best{0.025} & \best{25.95}/\best{0.045} & \best{27.16}/\best{0.045} \\
      \midrule
      \multicolumn{5}{@{}l}{\emph{Matched 10-episode eval.\ (official IWS script, PSNR range 2)}} \\
      IWS~\cite{wang2026iws}             & 29.85/0.039 & 33.21/0.024 & 30.77/0.039 & 30.23/0.051 \\
      \rowcolor{oursrow}
      \best{\base}                       & \best{30.60}/\best{0.038} & \best{35.68}/\best{0.017} & \best{33.10}/\best{0.025} & \best{33.14}/\best{0.029} \\
      \bottomrule
    \end{tabular*}
  \end{minipage}\hfill
  \begin{minipage}[t]{0.445\textwidth}\vspace{0pt}\centering
    \papertablestyle\setlength{\tabcolsep}{2.4pt}
    \begin{tabular*}{\linewidth}{@{\extracolsep{\fill}}lcccc@{}}
      \toprule
      Recorded outcomes\,\up & Mug & Sweep & Rope & Push-T \\
      \midrule
      IWS & \best{10/10} & 0.70 & 0.79 & 0.57 \\
      \rowcolor{oursrow}
      \best{\base} & \best{10/10} & \best{0.86} & \best{0.91} & \best{0.83} \\
      \bottomrule
    \end{tabular*}

    \vspace{0.55em}
    \begin{tabular*}{\linewidth}{@{\extracolsep{\fill}}lrr>{\columncolor{oursrow}}r@{}}
      \toprule
      Counterfactual action edits & IWS & \base & \best{\ours} \\
      \midrule
      Mug false placements\,\down      & 52/125 & 74/125 & \best{50/125} \\
      Rope raised route\,\up           & 16/30  & 25/30  & \best{30/30}  \\
      Sweep, both actions\,\up         & 6/10   & 7/10   & \best{9/10}   \\
      Push-T disp.\ err.\ (mm)\,\down  & 16.26  & 12.88  & \best{12.31}  \\
      Push-T yaw err.\ ($^\circ$)\,\down & 6.45 & 6.67   & \best{6.24}   \\
      \bottomrule
    \end{tabular*}
  \end{minipage}
  \vspace{-0.4em}
\end{table*}

%% file: tables/tab_franka_results.tex
\begin{table*}[t]
\caption{\textbf{Two-stage cross-embodiment grounding on dark Franka FR3.} \emph{Real-only SFT}: 33 dark real episodes ($\sim$9\,min); \emph{Twin-aug.\ SFT} (Stage~1): $+1,593$ balanced twin episodes with dual-domain PRoPE; \emph{\ours} (Stage~2): 60 Flow-DPO updates on 460 pairs with real replay. Automated strict check requires one intact block on/in the plate without wrist contradiction. Denominators count valid twin replays (Real-only: 23/28, 42/56; others: 28/28, 56/56); dark real init has 0 native twin successes across all models ($\dagger$ paired McNemar $p{<}0.05$ vs.\ Real-only; $\ddagger$ vs.\ Twin-aug.).}
\label{tab:franka_results}
\centering\papertablestyle\renewcommand{\arraystretch}{1.01}
\setlength{\tabcolsep}{5pt}
\begin{tabular*}{\textwidth}{@{\extracolsep{\fill}}llrr>{\columncolor{oursrow}}r@{}}\toprule
Held-out benchmark & Metric & Real-only SFT & Twin-aug.\ SFT & \best{\ours} \\ \midrule
\multirow{3}{*}{\makecell[l]{Dark real open-loop replay\\(20 test episodes: 10 succ / 10 fail)}}
 & Strict outcome agreement\,\up & 11/20 (55.0\%) & 16/20 (80.0\%) & \best{17/20 (85.0\%)}$^\dagger$ \\
 & Strict recall / false placement\,\up/\down & 2/10 \;/\; 1/10 & \best{7/10} \;/\; 1/10 & \best{7/10} \;/\; \best{0/10} \\
 & VLM evaluator agreement\,\up & 13/20 (65.0\%) & 16/20 (80.0\%) & \best{19/20 (95.0\%)}$^\dagger$ \\
\midrule
\multirow{2}{*}{\makecell[l]{Closed-loop, dark real init\\(7 scenes $\times$ 4 seeds = 28)}}
 & Strict agreement with twin\,\up & 10/23 (43.5\%) & 25/28 (89.3\%)$^\dagger$ & \best{28/28 (100.0\%)}$^\dagger$ \\
 & Strict false placements\,\down & 13/23 (56.5\%) & 3/28 (10.7\%)$^\dagger$ & \best{0/28 (0.0\%)}$^\dagger$ \\
\midrule
\multirow{4}{*}{\makecell[l]{Closed-loop, twin init\\(7 scenes $\times$ 8 seeds = 56)}}
 & Strict agreement with twin\,\up & 25/42 (59.5\%) & \best{46/56 (82.1\%)}$^\dagger$ & 45/56 (80.4\%)$^\dagger$ \\
 & Strict false placements\,\down & 15/42 (35.7\%) & 7/56 (12.5\%) & \best{2/56 (3.6\%)}$^\dagger$ \\
 & Confirmed successes (strict / VLM)\,\up & 0 \;/\; 1 & 1 \;/\; 2 & \best{3 \;/\; 7} \\
 & Realized policy twin successes\,\up & 2/42 (4.8\%) & 4/56 (7.1\%) & \best{12/56 (21.4\%)}$^\ddagger$ \\
\bottomrule\end{tabular*}
\vspace{-0.85em}
\end{table*}

%% file: tables/tab_franka_ranking.tex
\begin{table*}[t]
\caption{\textbf{Twin-referenced nine-policy closed-loop ranking and grasp fidelity on Franka FR3.} \emph{Left}: Nine \policy checkpoints (0\%--65\% native twin success, 7 held-out scenes; 28 rollouts/policy and 56 at step 2k, totaling 280 for Twin-aug./\ours; Real-only uses 14 on five non-2k checkpoints, totaling 210); 4,000 episode-level bootstrap resamples within each policy ($\star$ 95\% CI $>0$, $P(\rho{>}0){\ge}0.99$). \emph{Right}: Held-out grasp-offset windows (118 clips: 76 lifts, 42 misses) and twin-init closed-loop grasp precision (56 episodes; $\ddagger$ McNemar $p{<}0.05$ vs.\ Twin-aug.).}
\label{tab:franka_ranking}
\centering
\begin{minipage}[t]{0.555\textwidth}\vspace{0pt}\centering\papertablestyle\renewcommand{\arraystretch}{1.01}\setlength{\tabcolsep}{3.0pt}
\begin{tabular*}{\linewidth}{@{\extracolsep{\fill}}lrr>{\columncolor{oursrow}}r@{}}\toprule
Nine-policy ranking (0\%--65\% truth) & Real-only & Twin-aug. & \best{\ours} \\ \midrule
Spearman $\rho$ (strict)\,\up & 0.39 & 0.24 & \best{0.77}$^\star$ \\
\hspace{0.6em}95\% bootstrap CI & $[-0.13,0.75]$ & $[-0.18,0.69]$ & $[0.12,0.89]$ \\
Spearman $\rho$ (VLM evaluator)\,\up & 0.46 & 0.23 & \best{0.67}$^\star$ \\
\hspace{0.6em}95\% bootstrap CI (VLM) & $[-0.19,0.78]$ & $[-0.15,0.63]$ & $[0.15,0.85]$ \\
\hspace{0.6em}Success-rate MAE (VLM, pp)\,\down & 17.8 & 15.9 & \best{14.8} \\
\midrule
All policy pairs ordered (of 36)\,\up & 23.5 (65.3\%) & 22.0 (61.1\%) & \best{29.0 (80.6\%)} \\
Clear pairs $\ge$15\,pp (of 23)\,\up & 17.5 (76.1\%) & 14.0 (60.9\%) & \best{21.5 (93.5\%)} \\
\midrule
Untrained policy false placements\,\down & 3/28 (10.7\%) & \best{0/28 (0.0\%)} & \best{0/28 (0.0\%)} \\
Monotonic across four tiers? & No & No & \best{Yes ($\rho{=}1.0$)} \\
\bottomrule\end{tabular*}
\end{minipage}\hfill
\begin{minipage}[t]{0.425\textwidth}\vspace{0pt}\centering\papertablestyle\renewcommand{\arraystretch}{1.06}\setlength{\tabcolsep}{2.6pt}
\begin{tabular*}{\linewidth}{@{\extracolsep{\fill}}lrr>{\columncolor{oursrow}}r@{}}\toprule
Contact and grasp fidelity & Real-only & Twin-aug. & \best{\ours} \\ \midrule
\multicolumn{4}{@{}l}{\emph{Held-out grasp-offset windows (118 clips)}} \\
Outcome agreement\,\up & \best{99/118} & 84/118 & \best{99/118}$^\ddagger$ \\
Balanced accuracy\,\up & 81.6\% & 74.4\% & \best{84.8\%} \\
Positive lift recall\,\up & \best{89.5\%} & 63.2\% & 81.6\% \\
Negative false lift\,\down & 26.2\% & 14.3\% & \best{11.9\%} \\
\midrule
\multicolumn{4}{@{}l}{\emph{Closed-loop grasp precision (56 episodes)}} \\
Realized twin lifts\,\up & --- & 7/56 & \best{15/56}$^\ddagger$ \\
Median closure miss\,\down & --- & 59.9\,mm & \best{38.1\,mm} \\
\bottomrule\end{tabular*}
\end{minipage}
\vspace{-0.15em}
\end{table*}

%% file: sec/5_conclusion.tex
\section{Conclusion and Limitations}
\label{sec:conclusion}
Pixel reconstruction alone underweights contact physics and observes only a single executed outcome per demonstration. \framework pairs a 33B video generator with a training-time calibrated digital twin and aligns contact fidelity offline via \method, running purely from camera images and joint actions at test time. Across Piper, four IWS materials, and a dark 33-demo Franka FR3 rig, twin supervision improves physical outcome fidelity, grasp calibration, counterfactual generalization, and closed-loop policy evaluation, while our bias decomposition exposes and halves rendering hallucination.

\paragraph{Limitations.}
First, \framework requires a training-time twin; while one rig calibration amortizes across tasks and geometric projections handle soft and granular materials, cluttered open-world scenes will benefit from automated asset reconstruction~\cite{dai2024acdc,zhang2026code2worlds2}. Second, twin physics bounds preference quality, and our multi-policy rankings use calibrated twin ground truth; pairing them with large-scale hardware closed-loop ranking remains future work. Third, autoregressive 33B generation remains heavier than lightweight dynamics models, motivating few-step distillation for fast planning.

\paragraph{Acknowledgements.}
This work is supported by KlingAI. We thank our colleagues at KlingAI Research for insightful discussions, infrastructure support, and real-robot evaluation assistance. Videos: \projecturl.

%% file: sec/A_appendix.tex
\section{System Calibration, Action Encoding, and Pretraining}
\label{app:system}

\begin{figure}[b]
  \centering
  \includegraphics[width=\columnwidth]{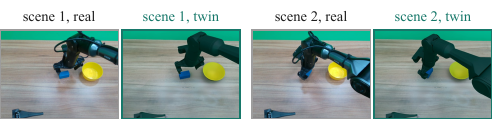}
  \vspace{-1.2em}
  \caption{\textbf{Workcell twin calibration and silhouette alignment.} Real camera views compared against calibrated Isaac Sim renders under identical initial states.}
  \label{fig:app_twin}
  \vspace{-0.3em}
\end{figure}

\paragraph{Workcell calibration and twin reconstruction.}
We calibrate the head and two wrist cameras once for the Piper rig using a checkerboard, refine camera extrinsics against monocular depth~\cite{da3_2025}, and place measured meshes of the block and bowl at their recorded poses in Isaac Sim~\cite{isaacsim}. The Piper arm uses manufacturer joint limits and a rigid convex hull for its 3.5\,mm finger pads, with shared actuator and contact parameters across all scenes. Across held-out scenes, camera reprojection error is 1.6--2.5\,px, head-view gripper offset is 3--7\,px, and object silhouette IoU is 0.85--0.98 (\cref{fig:app_twin}).

\paragraph{Unified 32-channel action layout.}
MiniMax H3 (33B)~\cite{minimaxh3} synchronizes stereo audio tokens to video frames. Joint actions inherit this alignment with one stereo channel per arm (left arm first in bimanual tasks), while action tokens carry no denoising loss. We train the input projection and rank-128 LoRA adapters (scaling factor 256) in attention and feed-forward layers. Across all embodiments, the 32 action channels encode:
\begin{itemize}[leftmargin=*,itemsep=1pt,topsep=2pt]
  \item \emph{Channels 0--7:} Arm joints by kinematic role (shoulder yaw, pitch, roll; elbow pitch; forearm roll; wrist pitch, yaw; tool roll), normalized per embodiment using 1st and 99th percentiles.
  \item \emph{Channel 8:} Normalized gripper opening in $[0,1]$.
  \item \emph{Channels 9--18:} Torso height, forward offset, orientation, head yaw/pitch, and mobile base velocity (shared across arms).
  \item \emph{Channels 19--30:} One-hot embodiment identifier.
  \item \emph{Channel 31:} Null-action flag (0 during normal action conditioning; set to 1 with zeroed actions on 10\% of training windows as dropout).
\end{itemize}

\input{tables/tab_corpus}
\input{tables/tab_probe}

\paragraph{Multi-embodiment pretraining, calibration, and action sensitivity.}
\Cref{tab:corpus} summarizes the eight gripper embodiments in RoboCOIN~\cite{robocoin2025} (447 collections, 124,570 raw episodes before latency repair, idle trimming, and deduplication, yielding 426 collections, 107,196 cleaned episodes, and 644,263 non-overlapping 124-frame windows). Head extrinsics are estimated from gripper kinematics and wrist extrinsics via hand--eye calibration; 389 of the 426 cleaned collections pass split-half geometric consistency and use PRoPE~\cite{prope2025} across the 32 free rotary channels per attention head (ramped linearly from the identity over 500 steps, adding 7.7\% forward cost), while uncalibrated collections use standard RoPE. Pretraining runs in two stages: initial text-conditioned updates on the raw corpus followed by empty-text updates with PRoPE on the cleaned corpus. \Cref{tab:probe} reports the action-swap and arm-freeze sensitivity probe: empty-text conditioning enforces strong action responsiveness (18.3 and 18.2\,dB vs.\ 33.5 and 41.5\,dB with text prompts) while keeping nominal reconstruction PSNR within 1.3\,dB at matched steps. Workcell SFT adapts from stage-one weights across 1,634 twin episodes (first 124-frame, then 39-frame chunks); IWS and Franka SFT models start from the final pretrained checkpoint.

\clearpage
\section{Contact State Recovery, Reward Design, and \method Optimization}
\label{app:twinpo}

\paragraph{Mesh fitting, reward calibration, and task instantiations.}
On each 39-frame contact window for rigid manipulation (Piper and Franka), gripper poses are initialized from lagged forward kinematics and refined via differentiable PyTorch3D soft-silhouette rendering (20 warm-started Adam steps per frame with bounded correction $\|\Delta x_{\mathrm{trans}}\|\le 3\,\mathrm{cm}$, $\|\Delta x_{\mathrm{rot}}\|\le 10^\circ$), while object meshes are fitted to SAM~2 masks~\cite{ravi2024sam2} across all views. Signed gripper--object distance and gripper opening determine contact and release intervals. \Cref{tab:reward_terms} details all eight physical plausibility checks in $\Rlaw$, the hard rejection thresholds $H$, the action-tracking gate $g$, and the counterfactual terms $\Rcf$. Each raw check score $v$ is linearly normalized via $\phi_j(v)=\clip((v-m^{\mathrm{bad}}_j)/(m^{\mathrm{good}}_j-m^{\mathrm{bad}}_j),0,1)$ using medians from clean reference renders ($m^{\mathrm{good}}_j$) and synthetically corrupted renders ($m^{\mathrm{bad}}_j$). In \cref{eq:law}, geometric terms carry equal default weight $w_j{=}1.0$ ($0.8$ for $r_{\mathrm{smooth}}$, normalized to $\bar w_j$), $\mathcal{J}$ comprises all enabled geometric terms, and $\Rcf$ equally weights event-timing, contact-trajectory, and outcome agreement. On the four IWS tasks lacking rigid CAD meshes for the manipulated material, $\Phi(V)$ instantiates directly to task-matched geometric readouts compared against twin execution: two-view lift/hold and placement state (Mug), overhead rope mask overlap against the raised twin route (Rope), dustpan/pile mask overlap distinguishing stationary vs.\ swept renders (Pile sweeping), and 2D planar T-block displacement and yaw error (Push-T). Because all rewards depend only on the candidate video and action window, we evaluate windows offline and cache every readout by clip hash for reuse across ablations.

\begin{figure}[t]
  \centering
  \includegraphics[width=\columnwidth]{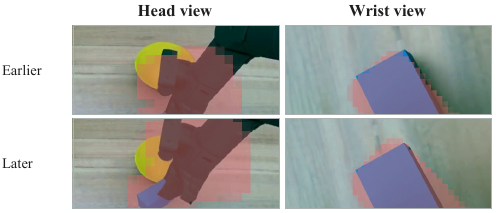}
  \vspace{-1.1em}
  \caption{\textbf{Contact-localized weighting in Flow-DPO.} Spatial masks $m_{t,u}$ highlight gripper and object latent tokens during the marked contact interval $\mathcal{T}_c$ ($\omega_t{=}1.0$ inside vs.\ $0.4$ outside), shared across preferred and rejected rollouts.}
  \label{fig:contact_weights}
  \vspace{-0.3em}
\end{figure}

\paragraph{Preference pair construction, VLM evaluator specification, and $\lambda_r$ selection.}
\Cref{tab:recipe} details the 194 workcell preference pairs (93 with generated winners and 101 with twin or real reference winners; rejected clips come from an earlier checkpoint to supply clean contact failures without blurring), and \cref{fig:contact_weights} illustrates the contact-weighted token mask $W_{t,u}$. \Cref{tab:adapter_settings} summarizes pair counts and demonstration anchor weights $\lambda_r$ across all seven experimental settings, following a simple coverage rule under a fixed 60-step budget: light anchoring ($\lambda_r{=}0.5$) suffices when preference pairs include nominal grasps, whereas counterfactual or closed-loop adapters trained mainly on edited or off-demonstration pairs use stronger anchoring ($\lambda_r{=}10$, or $100$ on the small 21-pair rope set) to preserve nominal dynamics. Across Piper, IWS, and Franka, both the automated outcome evaluator and the VLM reward baseline query a frozen Gemini Flash vision-language model (temperature $0.0$) on uniformly sampled multi-view keyframe contact sheets with a structured JSON schema scoring grasp, carry, release, final placement, and 0--10 visual/physical plausibility. \Cref{tab:negatives} documents controlled sensitivity checks covering negative source, visible contact contrast, winner hinge, update budget (60 vs.\ 90 steps), winner source, and open-loop monitoring.

\begin{figure*}[t]
  \centering
  \includegraphics[width=\textwidth]{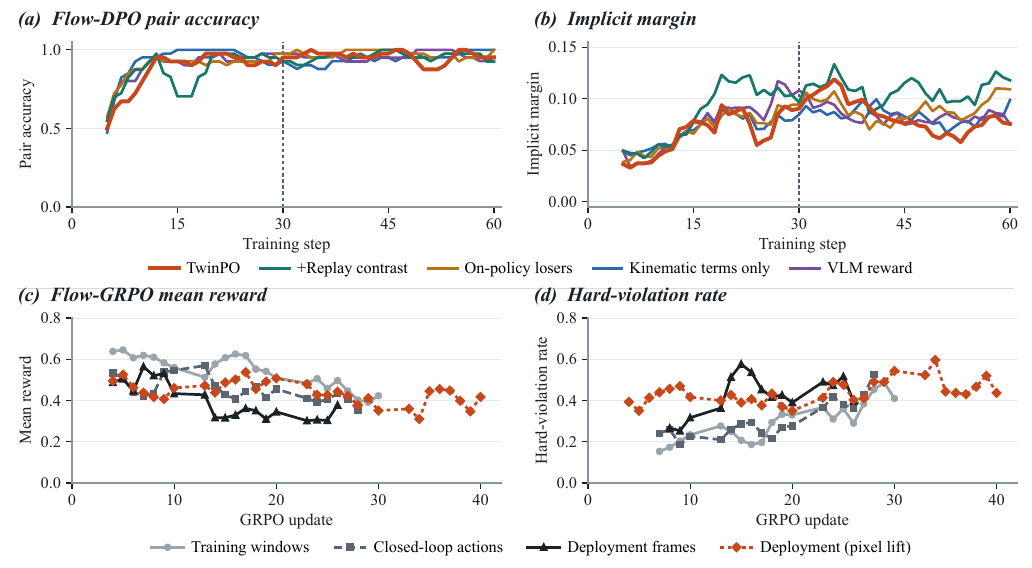}
  \vspace{-1.0em}
  \caption{\textbf{Training dynamics for offline Flow-DPO variants and online Flow-GRPO controls.} (a,b)~All five offline preference variants reach 1.00 training pair accuracy with comparable implicit margins by step 60, yet diverge sharply on held-out rollouts (\cref{tab:ablation}: $+11$ for \ours vs.\ $-16$ for VLM reward baseline). (c,d)~Four closed-loop Flow-GRPO configurations fail to raise mean reward while hard physical violation rates climb.}
  \label{fig:training}
  \vspace{-0.3em}
\end{figure*}

\paragraph{Offline vs.\ online RL training diagnostics.}
As shown in \cref{fig:training}(a,b), both \ours and the VLM reward baseline reach 1.00 pair accuracy on training windows by update 60, confirming that held-out divergence ($+11$ vs.\ $-16$ in \cref{tab:ablation}) reflects reward quality rather than optimization failure. Continuing from \ours with online DiffusionNFT~\cite{zheng2026diffusionnft} draws 912 fresh rollouts across 114 updates, requiring $\sim$16$\times$ the offline compute budget without improving held-out agreement (124 vs.\ 127, $p{=}0.58$). Four online Flow-GRPO~\cite{liu2025flowgrpo} runs (\cref{fig:training}(c,d)) likewise underperform \base because group centering cancels shared misses when all sampled rollouts fail to lift the block and small-batch online variance degrades visual sharpness.

\begin{table}[t]
  \caption{\textbf{Summary of \method feedback and regularization weights across all experimental settings.} $\lambda_r$ weights the flow-matching anchor on recorded demonstrations.}
  \label{tab:adapter_settings}
  \centering\papertablestyle\setlength{\tabcolsep}{2.4pt}
  \begin{tabular*}{\columnwidth}{@{\extracolsep{\fill}}l>{\raggedright\arraybackslash}p{3.65cm}rr@{}}\toprule
  Setting & Preference feedback & Pairs & $\lambda_r$ \\ \midrule
  Piper workcell & Multi-view contact and twin match & 194 & 0.5 \\
  Piper closed-loop & Replay + policy rollout contact & $194{+}127$ & 10 \\
  \addlinespace[2pt]
  IWS Mug grasping & Two-view lift and hold vs.\ twin & 59 & 10 \\
  IWS Rope routing & Overhead rope mask vs.\ twin route & 21 & 100 \\
  IWS Pile sweeping & Stationary vs.\ moving pile renders & 8 & 10 \\
  IWS Push-T & Differential displacement and yaw & 24 & 10 \\
  \addlinespace[2pt]
  Dark Franka FR3 & Two-view contact and lift vs.\ twin & 460 & 10 \\
  \bottomrule\end{tabular*}
  \vspace{-0.3em}
\end{table}

\input{tables/tab_reward_terms}
\input{tables/tab_recipe}
\input{tables/tab_negatives}

\clearpage
\section{Extended Workcell Verification and Closed-Loop Diagnostics}

\begin{figure*}[t]
  \centering
  \includegraphics[width=\textwidth]{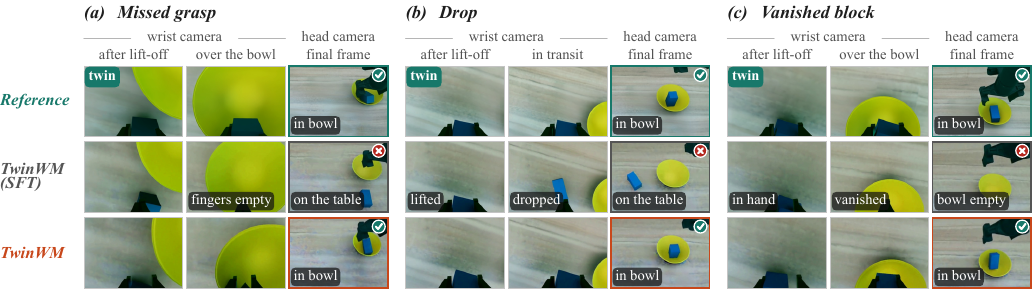}
  \vspace{-1.2em}
  \caption{\textbf{Contact failure modes resolved under identical joint actions on the Piper workcell.} Across held-out layouts, \base (a)~misses the initial grasp, (b)~drops the block during transport, or (c)~loses the block above the bowl. \ours reproduces the physical placement across all three cases.}
  \label{fig:qual_supp}
  \vspace{-0.3em}
\end{figure*}

\label{app:workcell}

\begin{figure}[t]
  \centering
  \includegraphics[width=\columnwidth]{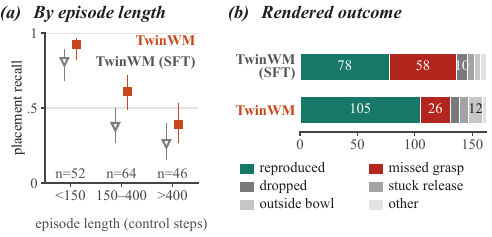}
  \vspace{-1.1em}
  \caption{\textbf{Workcell placement recall by rollout length and failure-mode breakdown.} Evaluated across 162 successful twin replays (two seeds). (a)~\ours improves recall across every episode-length bin, including sequences longer than 400 steps. (b)~Missed grasps drop by 55\% (58 to 26).}
  \label{fig:modes}
  \vspace{-0.3em}
\end{figure}

\begin{figure*}[t]
  \centering
  \begin{minipage}[t]{0.48\textwidth}\vspace{0pt}
    \captionsetup{type=table}
    \caption{\textbf{Blinded human audit vs.\ VLM evaluator on the Piper workcell.} VLM scores cover all 316 held-out replays per model; human scores aggregate stratified consensus ratings across 60 matched pairs (120 clips).}
    \label{tab:blind_audit}
    \centering\papertablestyle
    \setlength{\tabcolsep}{2.3pt}
    \begin{tabular*}{\linewidth}{@{\extracolsep{\fill}}lr>{\columncolor{oursrow}}rr@{}}\toprule
    Metric (\%)\,\up & \base & \best{\ours} & Gain (pp) \\ \midrule
    Placement recall (VLM) & 48.1 & \best{64.8} & $+16.7$ \\
    Placement recall (human) & 50.9 & \best{63.4} & $+12.5$ \\
    \midrule
    Outcome agreement (human) & 73.0 & \best{80.6} & $+7.6$ \\
    \bottomrule\end{tabular*}\par\smallskip
    \raggedright\footnotesize 95\% confidence intervals for human gains: $[5.6, 18.8]$\,pp for placement recall and $[2.6, 12.7]$\,pp for agreement.

    \vspace{1.1em}
    \captionsetup{type=table}
    \caption{\textbf{Repeatability controls on the Piper workcell.} Each row isolates one source of stochasticity across repeated evaluations.}
    \label{tab:floors}
    \centering\papertablestyle
    \setlength{\tabcolsep}{3pt}
    \begin{tabular*}{\linewidth}{@{\extracolsep{\fill}}>{\raggedright\arraybackslash}p{2.05cm}>{\raggedright\arraybackslash}p{3.05cm}>{\raggedright\arraybackslash}p{2.35cm}@{}}
      \toprule
      Source varied & Evaluation endpoint & Repeatability \\
      \midrule
      WM sampling seed & Open-loop agreement & 0.73 held-out; 0.87 train \\
      WM sampling seed & Nominal 30-ep.\ readout & 6 vs.\ 7 succ.; 25 vs.\ 24 agree \\
      Twin physics seed & Self-replay (69 ep.) & 68/69 overall; 25/26 recall \\
      Twin policy seed & Closed-loop agree.\ (110) & 0.69 \\
      \bottomrule
    \end{tabular*}
  \end{minipage}\hfill
  \begin{minipage}[t]{0.48\textwidth}\vspace{0pt}
    \centering
    \includegraphics[width=\linewidth]{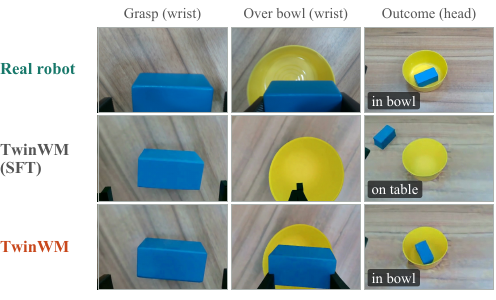}
    \vspace{-1.1em}
    \caption{\textbf{Real-image initialization on held-out Piper demonstrations.} Given real wrist and head first frames and identical recorded actions, \base fails to lift the block while \ours reproduces the real placement across views.}
    \label{fig:real_grasp}

    \vspace{0.9em}
    \captionsetup{type=table}
    \caption{\textbf{Pixel reconstruction fidelity under identical actions.} Evaluated on 30 Piper workcell replays against matched twin renders (all three views, paired bootstrap 95\% CI). Physical contact accuracy improves sharply with only minor pixel-metric shifts.}
    \label{tab:pixel}
    \centering\papertablestyle
    \setlength{\tabcolsep}{2.2pt}
    \begin{tabular*}{\linewidth}{@{\extracolsep{\fill}}lc>{\columncolor{oursrow}}ccc@{}}
      \toprule
      Metric & \makecell{TwinWM\\(SFT)} & \best{\ours} & $\Delta$ [95\% CI] & Better \\
      \midrule
      SSIM\,\up    & \best{0.832} & 0.813 & $-0.019$ [$-0.022$, $-0.017$] & 0/30 \\
      LPIPS\,\down & \best{0.280} & 0.302 & $+0.023$ [$+0.018$, $+0.028$] & 2/30 \\
      PSNR (dB)\,\up & \best{19.95} & 19.54 & $-0.40$ [$-0.66$, $-0.16$]   & 8/30 \\
      \bottomrule
    \end{tabular*}
  \end{minipage}
\end{figure*}

\paragraph{Open-loop protocol, horizon breakdown, and human audit.}
The 158 held-out workcell trajectories combine 100 policy rollouts, 30 nominal demonstrations, and 28 additional successful trajectories across 18 unseen layouts, spanning up to 22 autoregressive chunks and sampled at two seeds (316 replays, 162 twin successes). \Cref{fig:modes} breaks down placement recall by rollout duration and failure mode, showing consistent gains even beyond 400 steps and a 55\% reduction in missed grasps (58 to 26). \Cref{tab:offset_counts,tab:lift_windows} report per-bin lift counts and complete bootstrap confidence intervals across all grasp-offset ablations. In the blinded human audit (\cref{tab:blind_audit}), two annotators rated 60 matched pairs (120 clips) stratified by twin outcome and VLM agreement (95.8\% initial agreement, $\kappa{=}0.90$), with a third blinded adjudicator resolving 14 borderline cases; weighted by stratum, VLM agreement with human consensus reaches 96.1\% for \base and 97.5\% for \ours. \Cref{tab:floors} establishes repeatability ceilings across world-model sampling seeds, twin physics seeds, and closed-loop policy seeds.

\paragraph{Real-image initialization, pixel metrics, and perceptual diagnostics.}
Across 15 successful real teleoperation demonstrations replayed twice from real first frames (\cref{fig:real_grasp}), \ours reproduces 15/30 placements versus 3/30 for \base, improving 6 demonstrations with zero regressions on each seed individually (seed 0: 2/15 to 8/15; seed 1: 1/15 to 7/15; exact sign test $p{=}0.031$ each). On 30 matched replays against twin renders (\cref{tab:pixel}), \ours shifts frame-level PSNR by $-0.40$\,dB, SSIM by $-0.019$, and LPIPS by $+0.023$. Consistent with \cref{fig:plateau}, pixel metrics decouple from contact accuracy, whereas closed-loop VLM diagnostics across 60 episodes (\cref{tab:quality}) improve on every perceptual axis (object integrity $9.4 \to 9.8$, robot appearance $9.7 \to 9.8$, physical plausibility $9.5 \to 9.8$, temporal consistency $9.4 \to 9.6$) and cut flagged artifacts to 6/60 (vs.\ 17/60 for the VLM reward baseline and 20/60 for kinematic-only feedback).

\paragraph{Closed-loop timing and pair collection.}
In closed-loop evaluation, \policy outputs 16 actions at 15\,Hz, interpolated to 27 frames at 25\,Hz with the final action held for the remaining 12 frames of each 39-frame chunk; the controller advances by 27 predicted frames per step (108 frames / 4.3\,s in four calls). Without closed-loop pairs, the open-loop workcell model ($\lambda_r{=}0.5$) improves rank correlation slightly ($\rho{=}0.649$ vs.\ $0.616$) but exhibits success-rate drift (MAE 0.152) under off-demonstration policy states. Collecting 278 closed-loop rollouts from two checkpoints across five training layouts yields 127 contact pairs; training the closed-loop adapter ($\lambda_r{=}10$) cuts MAE to 0.030 and lifts Spearman $\rho$ to 0.895 (\cref{tab:policy_replay}).

\input{tables/tab_offset_counts}
\input{tables/tab_lift_windows}

\input{tables/tab_quality}

\clearpage
\begin{strip}
  \centering
  \vspace{-1.1em}
  \includegraphics[width=\textwidth]{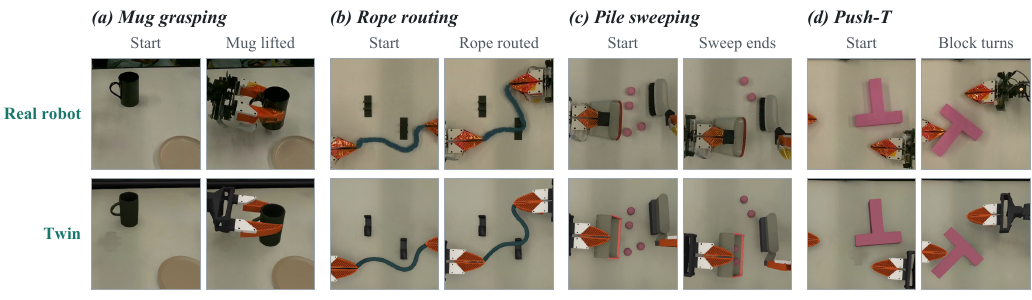}
  \vspace{-0.1em}
  \captionof{figure}{\textbf{Digital twin verification on all four IWS tasks.} Each pair compares initial object layout and terminal outcome under identical recorded robot actions in real video and the calibrated Isaac Sim twin.}
  \label{fig:iws_reconstruction}
  \vspace{-0.35em}
\end{strip}

\section{Extended IWS Benchmarks and Per-Camera Breakdown}

\begin{figure*}[t]
  \centering
  \includegraphics[width=0.94\textwidth]{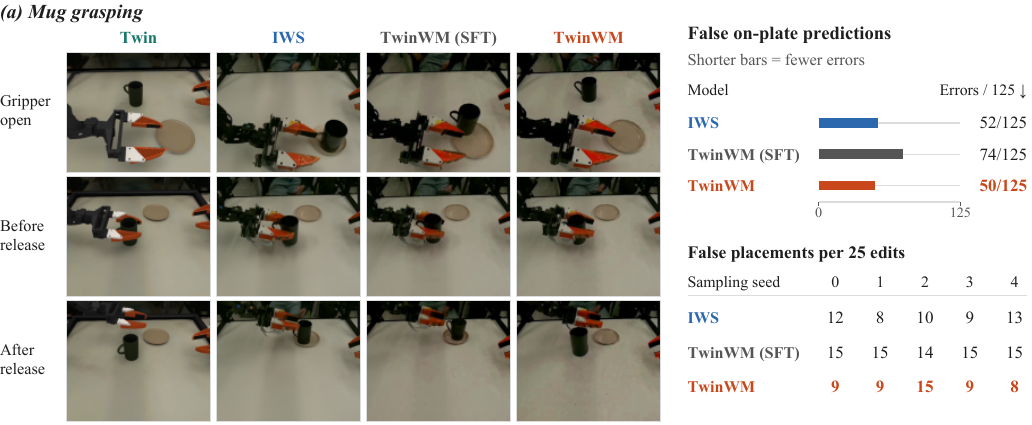}\par\vspace{3pt}
  \includegraphics[width=0.94\textwidth]{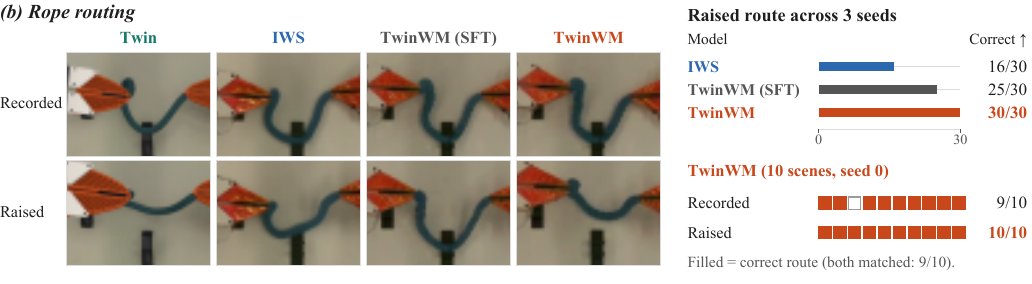}
  \vspace{-0.6em}
  \caption{\textbf{Full counterfactual mug grasping and rope routing results on IWS.} (a)~\emph{Mug grasping} (rigid): keep-open (top) and early release (bottom) with per-seed false-placement breakdown (50/125 vs.\ 52/125 and 74/125). (b)~\emph{Rope routing} (deformable): recorded vs.\ raised grippers across 3 seeds (30/30) and 10 scenes at seed 0 (9/10 both matched).}
  \label{fig:mug_rope_edits}
  \vspace{-0.3em}
\end{figure*}

\begin{figure*}[t]
  \centering
  \includegraphics[width=0.94\textwidth]{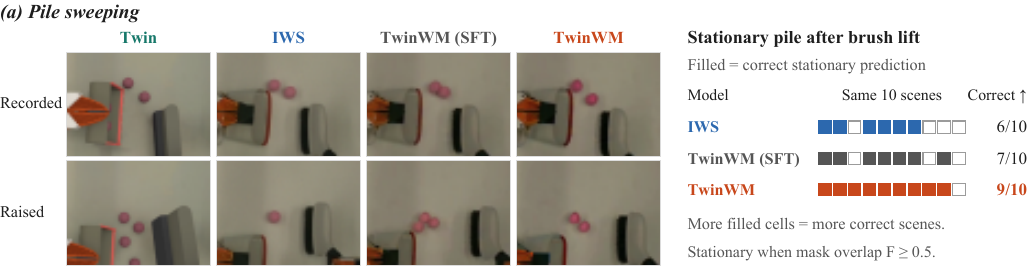}\par\vspace{3pt}
  \includegraphics[width=0.94\textwidth]{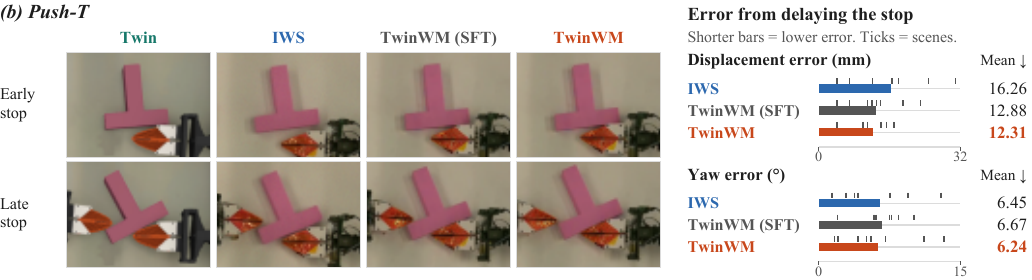}
  \vspace{-0.6em}
  \caption{\textbf{Full counterfactual pile sweeping and Push-T results on IWS.} (a)~\emph{Pile sweeping} (granular; Episode 576, seed 1) with 10-scene stationary accuracy ($F{\ge}0.5$). (b)~\emph{Push-T} (planar pushing; Episode 594) with displacement and yaw error distributions across eight held-out scenes (2 seeds).}
  \label{fig:iws_sweep_push}
  \vspace{-0.3em}
\end{figure*}

\label{app:iws}

\paragraph{Shared ViperX calibration and twin verification.}
Without vendor CAD models for the finger pads or separate checkerboard sessions, a single shared ViperX calibration recovers arm bases, joint offsets, and finger silhouettes directly from dataset recordings across all four IWS tasks (\cref{fig:iws_reconstruction}). Verified on 18 recordings per task: (i)~the mug twin matches lift outcomes on 15/18 recordings (VLM evaluator matches 25/26 edited renders and 47/49 decidable real clips); (ii)~the rope twin achieves 12.5\,mm median Chamfer distance to real silhouettes (raising both grippers yields 75--80\,mm lift in the twin vs.\ 30--40\,mm after IWS height clipping); (iii)~the sweeping twin matches dustpan ball counts on 18/18 recordings and keeps every ball within 5\,mm under the raised brush; and (iv)~on Push-T, stopping before versus after contact cleanly separates stationary and moving outcomes on 8 of 10 validation scenes.

\begin{figure*}[t]
  \centering
  \begin{minipage}[t]{0.48\textwidth}\vspace{0pt}
    \captionsetup{type=table}
    \caption{\textbf{Per-camera video reconstruction on IWS validation splits.} Evaluated across 192 predicted frames plus initial frame at $128{\times}128$ (IWS releases only the top view for Push-T).}
    \label{tab:iws_cam}
    \centering\papertablestyle\setlength{\tabcolsep}{2.1pt}
    \begin{tabular*}{\linewidth}{@{\extracolsep{\fill}}lr>{\columncolor{oursrow}}rr>{\columncolor{oursrow}}r@{}}\toprule
     & \multicolumn{2}{c}{PSNR (dB)\,\up} & \multicolumn{2}{c}{LPIPS\,\down} \\
    \cmidrule(lr){2-3}\cmidrule(l){4-5}
    Task and view & IWS & \makecell[r]{\best{TwinWM}\\\best{(SFT)}} & IWS & \makecell[r]{\best{TwinWM}\\\best{(SFT)}} \\ \midrule
    Mug (cam 0) & 29.10 & \best{30.03} & 0.045 & \best{0.042} \\
    Mug (cam 1) & 30.61 & \best{31.17} & \best{0.033} & 0.034 \\
    \addlinespace[2pt]
    Sweep (cam 0) & 32.79 & \best{35.41} & 0.028 & \best{0.020} \\
    Sweep (cam 1) & 33.63 & \best{35.95} & 0.020 & \best{0.014} \\
    \addlinespace[2pt]
    Rope (cam 0) & 30.10 & \best{32.48} & 0.049 & \best{0.029} \\
    Rope (cam 1) & 31.44 & \best{33.72} & 0.029 & \best{0.022} \\
    \addlinespace[2pt]
    Push-T (cam 0) & N/A & 31.47 & N/A & 0.037 \\
    Push-T (cam 1) & 30.23 & \best{33.14} & 0.051 & \best{0.029} \\
    \bottomrule\end{tabular*}\par\smallskip\raggedright\footnotesize
    Following the official IWS evaluation script, PSNR uses a data range of 2 for images scaled to $[0,1]$ ($+6.02$\,dB relative to a range of 1).

    \vspace{1.0em}
    \captionsetup{type=table}
    \caption{\textbf{Final-mask F-score and reconstruction controls on IWS.} Averaged over the last five $128{\times}128$ overhead frames across ten validation episodes per task (2-pixel tolerance).}
    \label{tab:mask_controls}
    \centering\papertablestyle\setlength{\tabcolsep}{2.5pt}
    \begin{tabular*}{\linewidth}{@{\extracolsep{\fill}}lrrrr@{}}\toprule
    Mask F-score\,\up & Mug & Sweep & Rope & Push-T \\ \midrule
    \multicolumn{5}{@{}l}{\emph{Prediction under recorded actions}} \\
    \hspace{0.6em}IWS & 0.76 & 0.70 & 0.79 & 0.57 \\
    \rowcolor{oursrow}
    \hspace{0.6em}\best{\base} & \best{0.92} & \best{0.86} & \best{0.91} & \best{0.83} \\
    \addlinespace[2pt]
    \multicolumn{5}{@{}l}{\emph{Autoencoder reconstruction ceiling}} \\
    \hspace{0.6em}Our video VAE & $>0.999$ & 0.977 & 0.998 & $>0.999$ \\
    \hspace{0.6em}IWS video VAE & 0.998 & 0.978 & 0.998 & $>0.999$ \\
    \addlinespace[2pt]
    \multicolumn{5}{@{}l}{\emph{Null-motion controls}} \\
    \hspace{0.6em}Same episode, frame 0 & 0.07 & 0.12 & 0.12 & 0.24 \\
    \hspace{0.6em}Next episode, final frames & 0.09 & 0.41 & 0.15 & 0.09 \\
    \bottomrule\end{tabular*}
  \end{minipage}\hfill
  \begin{minipage}[t]{0.48\textwidth}\vspace{0pt}
    \centering
    \includegraphics[width=\linewidth]{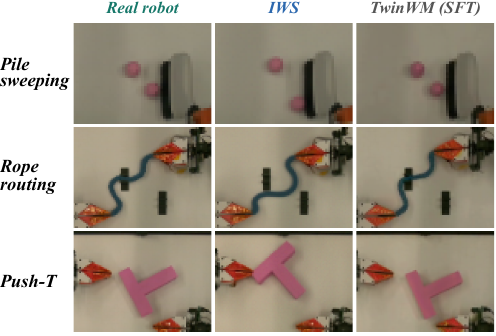}
    \vspace{-1.1em}
    \caption{\textbf{Final object poses after 192 recorded actions on IWS.} Top-view crops compare real recordings, released IWS models, and \base across pile spacing, rope routing around pegs, and Push-T orientation.}
    \label{fig:iws_replay_examples}

    \vspace{0.9em}
    \captionsetup{type=table}
    \caption{\textbf{Per-seed false placements on counterfactual mug edits.} Each seed evaluates the same 25 edits where the twin leaves the mug off the plate.}
    \label{tab:mug_seeds}
    \centering\papertablestyle
    \begin{tabular*}{\linewidth}{@{\extracolsep{\fill}}lrr>{\columncolor{oursrow}}r@{}}\toprule
    Seed & IWS & \base & \best{\ours} \\ \midrule
    0 & 12/25 & 15/25 & \best{9/25} \\
    1 & \best{8/25} & 15/25 & 9/25 \\
    2 & \best{10/25} & 14/25 & 15/25 \\
    3 & \best{9/25} & 15/25 & \best{9/25} \\
    4 & 13/25 & 15/25 & \best{8/25} \\
    \midrule
    All five seeds\,\down & 52/125 & 74/125 & \best{50/125} \\
    \bottomrule\end{tabular*}

    \vspace{0.9em}
    \captionsetup{type=table}
    \caption{\textbf{Detailed counterfactual breakdown on IWS mug grasping and rope routing (seed 0).} Top: false placements among off-plate twin outcomes. Bottom: scenes matching the raised twin route (low desired under recorded actions, high under raised actions).}
    \label{tab:cf_supp}
    \centering\papertablestyle
    \setlength{\tabcolsep}{2.0pt}
    \begin{tabular*}{\linewidth}{@{\extracolsep{\fill}}lrrr>{\columncolor{oursrow}}r@{}}\toprule
    Mug edit (errors\,\down) & Twin off & IWS & \base & \best{\ours} \\ \midrule
    Recorded & 4/10 & \best{1/4} & \best{1/4} & \best{1/4} \\
    Keep open & 9/10 & \best{4/9} & 6/9 & \best{4/9} \\
    Freeze & 10/10 & 3/10 & 3/10 & \best{2/10} \\
    Early release & 6/6 & 5/6 & 6/6 & \best{3/6} \\
    \midrule
    Rope action & & IWS & \base & \best{\ours} \\ \midrule
    Recorded (raised\,\down) & & 3/10 & 3/10 & \best{1/10} \\
    Raised (raised\,\up) & & 5/10 & 8/10 & \best{10/10} \\
    \bottomrule\end{tabular*}
  \end{minipage}
\end{figure*}

\paragraph{External baselines, per-camera metrics, and VAE controls.}
We hold out the last 10 training episodes per task for \base checkpoint selection (by task metric, breaking ties with PSNR), whereas released IWS checkpoints train on the full split and use separate per-camera models (10 history frames on sweeping, planar actions on Push-T). \Cref{tab:iws} (left) places our matched validation scores alongside the broader published benchmark ladder from Wang et al.~\cite{wang2026iws} (IWS, Dreamer4~\cite{hafner2025dreamer4}, Cosmos~\cite{cosmos2025}, UVA~\cite{li2025uva}, and DINO-WM~\cite{zhou2024dinowm}). Across all seven shared cameras (\cref{tab:iws_cam}), our unified two-view \base model achieves higher PSNR on every view and lower LPIPS on six of seven, with cleaner final object placement (\cref{fig:iws_replay_examples}). \Cref{tab:mask_controls} confirms that both video VAEs reconstruct ground-truth masks above 0.977, verifying that final-mask F-score gains stem from predictive dynamics rather than tokenizer differences.

\paragraph{Per-seed and per-edit counterfactual details.}
\Cref{tab:mug_seeds,tab:cf_supp} report per-seed and per-edit breakdowns complementing \cref{fig:mug_rope_edits,fig:iws_sweep_push}. On mug grasping, early release triggers once the mug lifts 3\,cm in the twin (reached in 6/10 validation grasps); across all five seeds (\cref{tab:mug_seeds}), \ours reduces false placements from 74/125 (\base) to 50/125 (vs.\ 52/125 for ten-frame IWS), cutting two-stage lift-and-placement MAE from 0.397 to 0.269 (32\%, $p{=}0.016$; IWS 0.231). On rope routing, both $\lambda_r{=}10$ and $\lambda_r{=}100$ reach 10/10 on raised actions at seed 0, with $\lambda_r{=}100$ reducing nominal recorded route errors to 1/10 (\cref{tab:cf_supp}). On pile sweeping, \cref{fig:iws_sweep_push}(a) showcases Episode 576 (seed 1) at native $480{\times}480$ resolution alongside the full 10-scene validation matrix (seed 0: 9/10 vs.\ 7/10 \base and 6/10 IWS; zero regressions on recorded sweeps). On Push-T, motion requires 30\,mm translation or $15^\circ$ rotation for three consecutive 5\,Hz frames; \ours improves upon both IWS and \base across displacement error (12.31\,mm), yaw error ($6.24^\circ$), and paired motion classification (15/16 vs.\ 14/16 \base and 13/16 IWS).

\clearpage
\begin{strip}
  \centering
  \vspace{-1.0em}
  \includegraphics[width=0.92\textwidth]{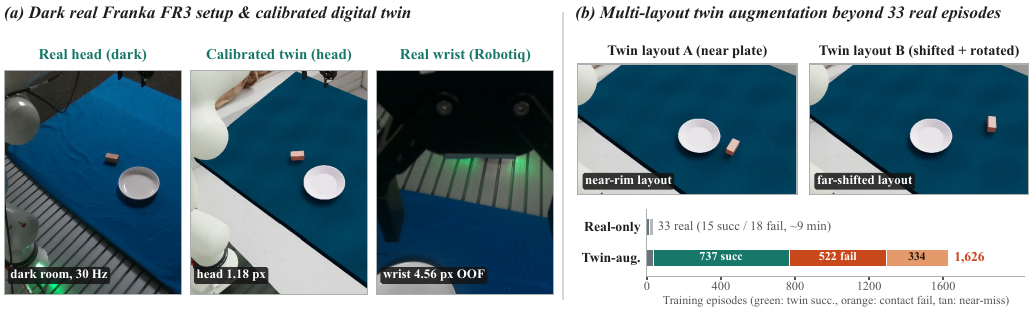}
  \vspace{0.15em}
  \captionof{figure}{\textbf{Cross-embodiment setup and balanced twin augmentation on dark Franka FR3.} (a)~Held-out dark-room scene on a 7-DoF Franka FR3 arm with black Robotiq gripper (head and single wrist views, 30\,Hz) paired with its calibrated Isaac Sim digital twin. (b)~Starting from 33 real training episodes ($\sim$9\,min), the twin supplies 1,593 per-scene balanced episodes spanning shifted layouts, contact drops, and near-miss closures.}
  \label{fig:franka_setup}
  \vspace{0.3em}
\end{strip}

\section{Extended Dark Franka FR3 Setup and Verification Protocol}
\label{app:franka}

\paragraph{Dataset split and dual-domain PRoPE calibration.}
The Franka FR3 task picks a wooden block from dark blue cloth into a white plate under dim lighting (\cref{fig:franka_setup}(a)). We collect 57 real episodes at 30\,Hz (27,932 frames: 27 successes, 30 failures), split into 33 train (15/18), 4 dev (2/2), and 20 held-out test episodes (10/10). Across 17 reconstructed Isaac Sim scenes (10 train, 7 held-out), dual-domain PRoPE achieves median calibration error of 1.18\,px (head) and 1.80\,px (wrist) in simulation (aligned for a 1-frame render buffer), and 1.68\,px (head) with 4.56\,px two-fold cross-validated wrist consistency on real demonstrations (aligned for a 1-frame kinematic lag).

\paragraph{Two-stage training recipe.}
\emph{Real-only SFT} fine-tunes solely on the 33 real training episodes (checkpoint average over steps 1,000--1,750). For Stage~1 (\emph{Twin-augmented SFT}), the twin generates 1,593 balanced episodes across the 10 training scenes (40\%--60\% success per scene: 737 successes including 313 shifted layouts, 522 contact and drop failures, and 334 near-miss closures; \cref{fig:franka_setup}(b)). Joint training mixes all 33 real and 1,593 twin episodes with dual-domain PRoPE for 5,024 steps (batch size 8, real sampling share 0.398, matching 1,000 real-only updates). For Stage~2 (\emph{\ours}), we run 60 Flow-DPO updates on top of Stage~1 ($\beta{=}100$, $\mathrm{lr}{=}5{\times}10^{-5}$, $\lambda_r{=}10$) using 460 preference pairs drawn from 4,655 balanced rollout evaluations, retaining PRoPE, demonstration flow-matching anchoring, and real SFT replay.

\paragraph{Strict verification and closed-loop protocol.}
Every Franka rollout is scored automatically by our frozen two-view VLM evaluator and a second automated strict end-frame check (same frozen VLM at temperature $0.0$, no human intervention) requiring a single intact wooden block resting on or inside the plate (rim included) without wrist-view contradiction; rollouts exhibiting duplicate or fragmented blocks are rejected. On a 60-clip blinded human audit (59 clips with a decidable human verdict and 1 unsure clip where the plate disappeared), the base VLM evaluator matches human labels on 31/31 negative predictions and 20/28 positive predictions (8 false positives); adding the strict end-frame check eliminates all 8/8 false positives and passes 18/18 human-confirmed placements (100\% precision, conservatively rejecting 2 ambiguous human positives).

In single-policy closed-loop rollouts (\cref{tab:franka_results}), we run a fine-tuned \policy policy (9/14 native twin success on the seven held-out scenes) inside each world model and replay identical actions in Isaac Sim. On dark real first frames (28 rollouts), no policy reaches native twin success under any model, directly isolating false-placement suppression; denominators count valid non-divergent twin replays (Real-only SFT: 23/28 under real initialization and 42/56 under twin initialization; Twin-augmented SFT and \ours: 28/28 and 56/56), and all reported paired McNemar tests also hold on jointly valid subsets (e.g., twin-initialized false placements 15/42 to 1/42, $p{<}0.001$; agreement 36/42 = 85.7\%, $p{=}0.027$).

In the nine-policy ranking benchmark (\cref{tab:franka_ranking}), the nine \policy checkpoints span four capability tiers in the twin: untrained (0\%, 0/14), two real-only policies (14\%--29\%, 2/14 and 4/14), and six twin-mix policies (34\%--65\%, 34--40 twin runs each). Both Twin-augmented SFT and \ours run 28 rollouts per policy (56 at step 2,000; 280 total), while Real-only SFT runs 28 on the three weak policies, 56 at step 2,000, and 14 on the remaining five checkpoints (210 total). Confidence intervals use 4,000 episode-level bootstrap resamples within each policy for both world-model rollouts and twin reference runs. On the six-policy subset spaced by $\ge$10\,pp in native twin success, \ours reaches $\rho{=}0.79$ (strict) and $\rho{=}0.89$ (VLM evaluator), while maintaining 0/28 strict false placements on the untrained policy (vs.\ 3/28 strict / 29\% VLM for Real-only SFT).

\begin{figure*}[t]
  \centering
  \includegraphics[width=0.84\textwidth]{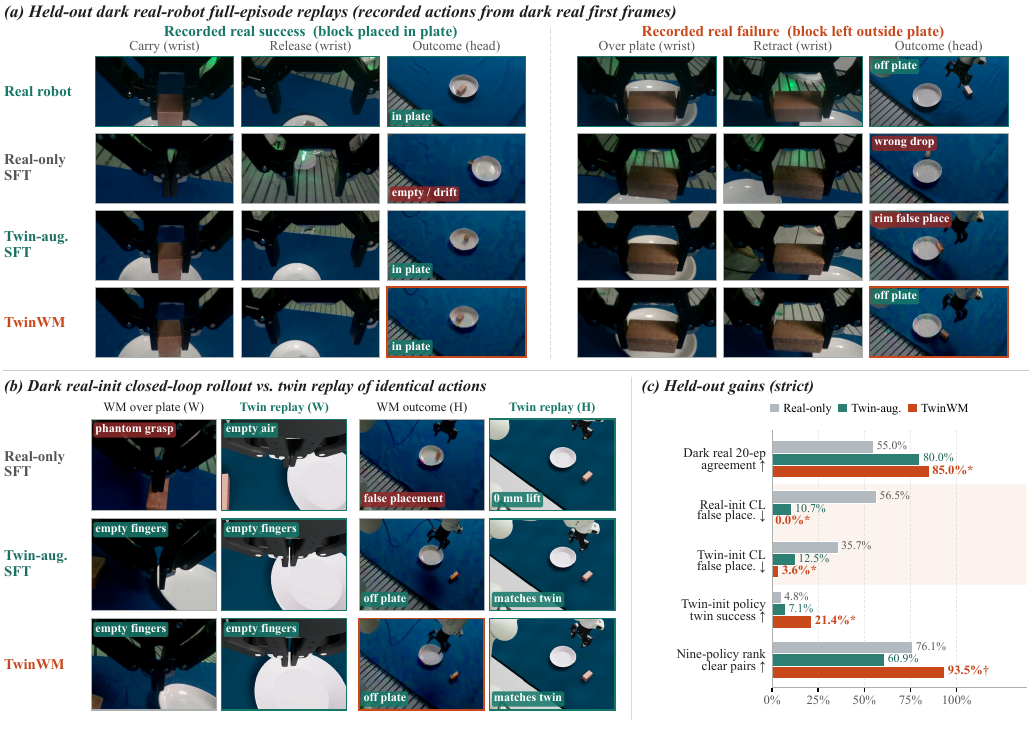}
  \vspace{-0.5em}
  \caption{\textbf{Full two-stage qualitative and quantitative progression on dark Franka FR3.} (a)~Four-row open-loop replays across both recorded success (left) and recorded failure (right), showing Stage~1's rim false placement eliminated by Stage~2 (\ours). (b)~Three-row dark real-init closed-loop rollouts paired with Isaac Sim twin replay of identical policy actions. (c)~Strict quantitative gains across held-out dark open-loop, closed-loop grounding, and nine-policy ranking ($*$ McNemar $p{<}0.05$; $\dagger$ $\rho{=}0.77$, 95\% CI $[0.12, 0.89]$).}
  \label{fig:franka_results_supp}
  \vspace{-0.3em}
\end{figure*}

%% file: tables/tab_corpus.tex
\begin{table}[t]
  \caption{\textbf{Multi-embodiment pretraining corpus (RoboCOIN~\cite{robocoin2025}) before cleaning.} \emph{Calibrated} lists collections passing split-half geometric consistency for head and both wrist cameras (share of episodes in parentheses). Head: median reprojection error (px) and split-half extrinsic shift (cm); Wrist: split-half hand--eye shift (cm).}
  \label{tab:corpus}
  \centering\papertablestyle
  \setlength{\tabcolsep}{1.8pt}
  \begin{tabular*}{\columnwidth}{@{\extracolsep{\fill}}lrrrccc@{}}
    \toprule
    Platform & Coll. & Episodes & Calibrated & \multicolumn{2}{c}{Head} & Wrist \\
    \midrule
    AI2 Alphabot 2      & 52  & 22,640  & 39 (65\%)   & 2.06 & 0.79 & 2.62 \\
    ALOHA               & 9   & 4,879   & 6 (69\%)    & 3.72 & 1.03 & 2.14 \\
    AgiBot-g1           & 34  & 8,178   & 33 (97\%)   & 3.80 & 1.33 & 1.68 \\
    Agilex Cobot Magic  & 151 & 44,334  & 130 (77\%)  & 2.46 & 0.90 & 3.00 \\
    Galaxea R1 Lite     & 109 & 9,757   & 109 (100\%) & 3.85 & 0.87 & 1.80 \\
    Galbot G1           & 44  & 10,225  & 42 (88\%)   & 1.87 & 0.86 & 3.45 \\
    Realman RMC-AIDA-L  & 35  & 19,105  & 33 (88\%)   & 1.25 & 0.60 & 3.22 \\
    Yinhe               & 13  & 5,452   & 2 (20\%)    & 1.98 & 0.48 & 3.54 \\
    \midrule
    Total               & 447 & 124,570 & 394 (78\%)  &      &      &      \\
    \bottomrule
  \end{tabular*}
  \vspace{-0.4em}
\end{table}

%% file: tables/tab_probe.tex
\begin{table}[t]
  \caption{\textbf{Action sensitivity probe (124-frame rollouts).} Top rows report PSNR (dB) between edited and nominal predictions sharing initial frame and noise (lower indicates stronger responsiveness to action edits); bottom row compares nominal prediction against ground truth.}
  \label{tab:probe}
  \centering\papertablestyle
  \setlength{\tabcolsep}{3pt}
  \begin{tabular*}{\columnwidth}{@{\extracolsep{\fill}}lcc>{\columncolor{oursrow}}c@{}}
    \toprule
    & \multicolumn{2}{c}{Text prompt} & \best{Null text} \\
    \cmidrule(lr){2-3}\cmidrule(l){4-4}
    Intervention & step 375 & step 750 & \best{step 3,375} \\
    \midrule
    Swapped episode actions\,\down & 30.7 & 33.5 & \best{18.3} \\
    Freeze arm still\,\down        & ---  & 41.5 & \best{18.2} \\
    Null-action dropout\,\down     & 20.3 & 25.4 & \best{17.3} \\
    \midrule
    Recorded actions vs.\ GT\,\up  & 15.8 & 18.5 & \best{18.8} \\
    \bottomrule
  \end{tabular*}
  \vspace{-0.4em}
\end{table}

%% file: tables/tab_reward_terms.tex
\begin{table*}[t]
  \caption{\textbf{Physical plausibility residuals and twin execution agreement terms.} Component scores $r_j \in [0,1]$ are computed over the contact interval $\mathcal{T}_c$ unless marked (full window). Tolerances incorporate measured sim-to-real kinematic residuals: $\delta_0 = 1\,\text{mm} + \text{object P95} + \text{finger P95}$ ($+3.5\,\text{mm}$ on the pad face); $d_{fo}$ denotes gripper--object distance; $\hat O_t$ is the fitted object pose; $\delta_t$ is penetration depth; $g_0$ is gravitational acceleration; P5 and P95 denote percentiles.}
  \label{tab:reward_terms}
  \centering
  \papertablestyle
  \setlength{\tabcolsep}{4pt}
  \begin{tabular}{@{}llp{7.4cm}p{3.6cm}@{}}
    \toprule
    Term & Targeted failure & Definition & Tolerance / fallback \\
    \midrule
    $r_{\text{pen}}$ & Interpenetration, table sinking & $1-\frac{1}{|\mathcal T_c|}\sum_t \max_{\text{pair}}\min(1,\max(0,\delta_t-\delta_0)/3\,\text{cm})$; 2D occlusion proxy when object confidence $<0.3$ & $\delta_0$ as above \\
    $r_{\text{grip}}$ & Action--render mismatch & One minus weighted fraction of frames with wrist finger IoU $<0.5$ or head-view shift $>10$\,px; grasp frames weighted $\times 2$ & -- \\
    $r_{\text{rigid}}$ (full) & Deformation, vanishing & Silhouette IoU below per-object P5$-0.05$, or mask area deviating $>15\%$ from rendered pose $\hat O_t$; lost object $\Rightarrow 0$ & Skip area check if $>50\%$ finger-occluded \\
    $r_{\text{causal}}$ (full) & Uncaused motion & Frames with displacement $>3$\,mm must be grasped ($d_{fo}\le5$\,mm, opening $\le$ width $+4$\,mm), pushed (single finger $d_{fo}\le5$\,mm, velocity within $60^\circ$ of contact normal), or in free fall with fitted $g'\in[0.6g_0,1.4g_0]$ & -- \\
    $r_{\text{support}}$ & Floating, sinking & Floating: gap $>1$\,cm and $d_{fo}>5$\,mm for $\ge3$ frames outside free fall; sinking: gap $<-\delta_0$ & Head-only view: $1.5\,\delta_0$ \\
    $r_{\text{inhand}}$ & In-hand slip & Drift of $\hat O_t$ relative to corrected gripper link within 5\,mm / $5^\circ$, linear to 2\,cm & Disabled if reference slip prob.\ $>0.5$ \\
    $r_{\text{smooth}}$ & Teleportation & Frames with acceleration $>3\times$ reference max or single-frame displacement $>5$\,cm while $d_{fo}>5$\,mm & -- \\
    $r_{\text{mv}}$ & Multi-view inconsistency & Per-view vs.\ joint pose fit differ $>2$\,cm, or one view silhouette residual $>2\times$ the others & Disabled if visible in one view \\
    \midrule
    Hard $H$ & Severe violation & Raw 3D penetration $>3$\,cm for $\ge3$ frames; any frame with lost object; finger IoU $<0.3$ for $\ge3$ frames & Sets $\R=0$ \\
    Gate $g$ & Action tracking failure & Conjunction of arm, finger, image-shift, action-correlation, opening, and trajectory checks & $g=0 \Rightarrow \R=0$ \\
    $\Rcf$ & Wrong timing or outcome & Event-time distance to twin interval, trajectory distance to twin band on $\mathcal T_c$, and outcome match with twin execution & Omitted without twin reference \\
    \midrule
    Total $\R$ & Combined reward & $(1-H)\,g\,\Rlaw\,[0.4+0.6\Rcf]$ with $\Rlaw=\tfrac12\sum_j\bar w_j r_j+\tfrac12\min_{j\in\mathcal J}r_j$; reduces to $(1-H)\,g\,\Rlaw$ without $\Rcf$ & Calibrated between reference median and corrupted renders \\
    \bottomrule
  \end{tabular}
\end{table*}

%% file: tables/tab_recipe.tex
\begin{table*}[t]
  \caption{\textbf{Workcell preference pair composition and Flow-DPO optimization settings.} All 194 pairs come from 39-frame contact windows across five layouts in one training scene ($K{=}4$ candidates, 30 denoising steps); evaluation spans 18 held-out layouts across 11 unseen scenes. Every pair satisfies $\R(V_w)-\R(V_l)\ge 0.1$ with a visible contact disagreement ($C{=}1$).}
  \label{tab:recipe}
  \centering
  \papertablestyle
  \setlength{\tabcolsep}{5pt}
  \begin{tabular}{@{}lp{5.8cm}p{5.5cm}c@{}}
    \toprule
    Contrast group & Preferred behavior ($V_w$) & Contrasted failure ($V_l$) & Pairs \\
    \midrule
    Nominal grasp and contact & Physically valid grasp and lift under nominal policy actions & Missed grasp, in-hand slip, or interpenetration on identical actions & 95 \\
    Counterfactual edits & Trajectory matching twin outcome under keep-open, freeze, or offset edits & Rollout hallucinating the nominal grasp despite the edited action & 87 \\
    Release and integrity & Clean release into bowl with intact rigid geometry & Sticky hover, misplaced release, or severe object deformation & 12 \\
    \midrule
    \multicolumn{3}{@{}l}{Total workcell preference pairs} & 194 \\
    \midrule
    \multicolumn{4}{@{}l}{\textbf{Optimization hyperparameters}} \\
    \multicolumn{4}{@{}p{15.6cm}}{Flow-DPO $\beta{=}100$; winner-loss hinge $\lambda_a{=}100$; demonstration flow-matching weight $\lambda_r{=}0.5$; temporal weight $1.0$ on $\mathcal{T}_c$ and $0.4$ outside; spatial token weight $1+4m_{t,u}$; rank-128 LoRA over frozen \base; learning rate $5{\times}10^{-5}$, 5-step warm-up, gradient clip 1.0, weight decay $10^{-4}$; batch size 8 pairs/step; 60 updates.} \\
    \bottomrule
  \end{tabular}
\end{table*}

%% file: tables/tab_negatives.tex
\begin{table*}[t]
  \caption{\textbf{Controlled \method design and training sensitivity checks on the Piper workcell.} Each row contrasts one training decision on the same backbone and candidate pool. Sharpness denotes the last-to-first table-region Laplacian ratio (1.0 indicates no visual blur drift).}
  \label{tab:negatives}
  \centering\papertablestyle
  \setlength{\tabcolsep}{4.5pt}
  \renewcommand{\arraystretch}{1.08}
  \begin{tabular*}{\textwidth}{@{\extracolsep{\fill}}p{2.4cm}p{4.8cm}p{2.9cm}p{5.5cm}@{}}
    \toprule
    Design factor & Controlled contrast & Endpoint & Finding \\
    \midrule
    Negative source & Current-checkpoint negatives vs.\ earlier-checkpoint negatives (\method) & Closed-loop success / 60; sharpness & 23 vs.\ 32 successes; current-checkpoint negatives blur both seeds (sharpness 0.88 / 0.82 vs.\ 1.00). \\
    Visible contrast & Final-outcome pairing vs.\ visible contact-event disagreement ($C{=}1$) & Held-out replays / 158; probe margin & Visible contact pairing gains 7--9 more agreements per 158 replays; outcome-only pairing yields near-zero probe margin. \\
    Winner hinge & Same DPO pairs with ($\lambda_a{=}100$) vs.\ without hinge & Winner loss; sharpness & Removing the hinge lets winner loss rise $+0.15$ (vs.\ $+0.07$) and visibly blurs long rollouts. \\
    Update budget & 60 vs.\ 90 steps; re-anchored second rounds & Closed-loop success / 30; release errors & Over-training drops success 18 to 9 and raises stuck releases 0 to 8; second rounds blur (0.77--0.80). \\
    Winner source & Generated-only (93) vs.\ reference-only (101) vs.\ mixed (104) vs.\ full (194) & Agreements / 158; lift-curve error & 105 / 112 / 126 / 127 agreements (\base: 116; ref vs.\ full $p{=}0.0015$); error 0.276 / 0.207 / -- / 0.038. \\
    Model selection & 16-clip open-loop monitor vs.\ full closed-loop evaluation & Variant ranking & Rankings disagree in all 8 comparisons; the 16-clip check reliably catches collapse only. \\
    \bottomrule
  \end{tabular*}
  \vspace{-0.4em}
\end{table*}

%% file: tables/tab_offset_counts.tex
\begin{table}[t]
  \caption{\textbf{Predicted lift counts across lateral grasp offsets.} First row: twin lifts and total windows per bin. Next two rows: predicted minus twin lift counts. Summing absolute discrepancies over 290 windows yields lift-curve errors of $41/290$ (\base) and $11/290$ (\ours), a 73\% reduction.}
  \label{tab:offset_counts}
  \centering
  {\papertablestyle\setlength{\tabcolsep}{3.0pt}
  \begin{tabularx}{\columnwidth}{@{}Xrrrrrr@{}}
  \toprule
  Offset (cm) & 0--1.5 & 1.5--2.5 & 2.5--3.5 & 3.5--4.5 & 4.5--6 & $\geq 6$ \\
  \midrule
  Twin lifts / windows & 64/71 & 55/70 & 18/38 & 1/21 & 0/36 & 0/54 \\
  \base $-$ twin & $-12$ & $-16$ & $-11$ & $\bm{+2}$ & $\bm{0}$ & $\bm{0}$ \\
  \rowcolor{oursrow}
  \best{\ours $-$ twin} & $\bm{0}$ & $\bm{-2}$ & $\bm{+2}$ & $+4$ & $+2$ & $+1$ \\
  \bottomrule\end{tabularx}}
\end{table}

%% file: tables/tab_lift_windows.tex
\begin{table}[t]
  \caption{\textbf{Grasp-offset lift calibration across training variants.} Window matches count exact agreement across 290 perturbed windows; lift-curve error weights bin-level probability errors by window count (95\% bootstrap intervals over 43 source trajectories). FM denotes flow matching.}
  \label{tab:lift_windows}
  \centering\papertablestyle
  \setlength{\tabcolsep}{4.0pt}
  \begin{tabularx}{\linewidth}{@{}Xrrr@{}}\toprule
  Method & Matches\,\up & Curve err.\,\down & 95\% CI \\ \midrule
  \base & 235 & 0.141 & $[0.091, 0.196]$ \\
  \rowcolor{oursrow}
  \best{$+$TwinPO (\ours)} & \best{249} & \best{0.038} & $[0.024, 0.090]$ \\
  $+$RFT on winners & 230 & 0.110 & $[0.073, 0.163]$ \\
  $+$VLM reward baseline & 216 & 0.221 & $[0.154, 0.295]$ \\
  $+$Kinematic terms only & 227 & 0.134 & $[0.079, 0.196]$ \\
  $+$$\Rlaw$ only & 237 & 0.128 & $[0.069, 0.188]$ \\
  $+$$\Rcf$ only & 239 & 0.072 & $[0.041, 0.129]$ \\
  \addlinespace[2pt]
  Twin-video FM added & 245 & 0.066 & $[0.030, 0.115]$ \\
  No demo anchor ($\lambda_r{=}0$) & 244 & 0.062 & $[0.031, 0.121]$ \\
  \bottomrule\end{tabularx}
\end{table}

%% file: tables/tab_quality.tex
\begin{table*}[t]
  \caption{\textbf{Closed-loop perceptual quality and artifact diagnostics across supervision variants.} Evaluated over 60 Piper episodes per model, rated 0--10 by the audited VLM evaluator. Whereas VLM reward and kinematic-only baselines sharply increase rendering artifacts, \ours improves every perceptual axis and minimizes artifacts.}
  \label{tab:quality}
  \centering\papertablestyle
  \setlength{\tabcolsep}{7.5pt}
  \begin{tabular}{@{}lcccccc@{}}
    \toprule
    & \multicolumn{2}{c}{Flagged artifact episodes\,\down} & \multicolumn{4}{c}{Perceptual quality score (0--10)\,\up} \\
    \cmidrule(lr){2-3}\cmidrule(l){4-7}
    Model & Any / 60 & Object / 60 & Object integrity & Robot appearance & Physical plausibility & Temporal consistency \\
    \midrule
    \base & 8 & 5 & 9.4 & 9.7 & 9.5 & 9.4 \\
    \rowcolor{oursrow}
    \best{$+$TwinPO (\ours)} & \best{6} & 3 & \best{9.8} & \best{9.8} & \best{9.8} & \best{9.6} \\
    $+$TwinPO (104 pairs) & 9 & \best{2} & 9.6 & 9.7 & 9.7 & 9.5 \\
    \midrule
    $+$On-policy replay contrast & 8 & 4 & 9.5 & 9.7 & 9.6 & 9.4 \\
    $+$RFT on winners & 11 & 6 & 9.3 & 9.6 & 9.5 & 9.2 \\
    $+$Kinematic terms only & 20 & 14 & 8.8 & 9.3 & 9.2 & 8.6 \\
    $+$VLM reward baseline & 17 & 5 & 9.3 & 9.4 & 9.4 & 9.0 \\
    \bottomrule
  \end{tabular}
  \vspace{-0.4em}
\end{table*}